\documentclass[letterpaper]{article}
\PassOptionsToPackage{table}{xcolor}
\usepackage{aaai2027}
\usepackage[hyphens]{url}
\usepackage{graphicx}
\usepackage{natbib}
\usepackage{caption}
\usepackage{amsmath}
\usepackage{amssymb}
\usepackage{booktabs}
\usepackage{multirow}
\usepackage{framed}
\definecolor{shadecolor}{gray}{0.95}
\usepackage{pifont}
\newcommand{\cmark}{\ding{51}}
\newcommand{\xmark}{\ding{55}}
\title{CRED: Contrastive Residual Embedding Decoding for Selective Concept Suppression in Large Language Models}

\author{
    Kai-Lin Yang\textsuperscript{\rm 1,\rm 2},
    Kumail Alhamoud\textsuperscript{\rm 3},
    Angela Li\textsuperscript{\rm 3},\\
    Yung-Hui Li\textsuperscript{\rm 2},
    Wen-Huang Cheng\textsuperscript{\rm 4},
    Hong-Han Shuai\textsuperscript{\rm 5}\corresponding
}
\affiliations{
    \textsuperscript{\rm 1}Institute of Artificial Intelligence Innovation, National Yang Ming Chiao Tung University, Hsinchu, Taiwan,\\
    \textsuperscript{\rm 2}Hon Hai Research Institute, Taipei, Taiwan,\\
    \textsuperscript{\rm 3}Massachusetts Institute of Technology, Cambridge, MA, USA,\\
    \textsuperscript{\rm 4}National Taiwan University, Taipei, Taiwan,\\
    \textsuperscript{\rm 5}National Yang Ming Chiao Tung University, Hsinchu, Taiwan\\
    k0yang.11@nycu.edu.tw, kumail@mit.edu, liangela@mit.edu, yunghui.li@foxconn.com, wenhuang@csie.ntu.edu.tw, hhshuai@nycu.edu.tw
}

\begin{document}
\maketitle
\newcommand{\modelnameshort}{CRED~}
\newcommand{\modelnamelong}{Contrastive Residual Embedding Decoding~}

\begin{abstract}
Large language models (LLMs) trained on web-scale data inevitably retain outdated, private, or undesired knowledge, raising concerns for privacy, safety, and reliability. Existing unlearning methods rely on retraining or finetuning, which is costly and risks catastrophic forgetting. We propose \modelnamelong (CRED), an inference-time framework for API-level suppression of restricted knowledge that requires \emph{no modification to the target LLM's parameters}. Given a query, \modelnameshort builds retrieval-augmented prompts from retain and suppression knowledge graphs, measures how far the original hidden state extends from the retain-conditioned state toward the suppress-conditioned state in multiple decoder layers, counteracts only that positive component, and fuses the corrected layers for decoding. On TOFU and MUSE-News, \modelnameshort lowers forget-set ROUGE to or below that of a model retrained without the restricted data, and prompting with the same retrieved evidence does not reproduce this suppression. Under a quantization deviation metric, CRED is robust to 8/4-bit inference. Among the evaluated inference-time baselines, \modelnameshort attains the PrivLeak closest to the retrained reference on MUSE-News.
\end{abstract}

\begin{links}
    \link{Code}{https://github.com/K0BigYang/CRED}
\end{links}

\begin{figure}[t]
\centering
\includegraphics[width=\columnwidth]{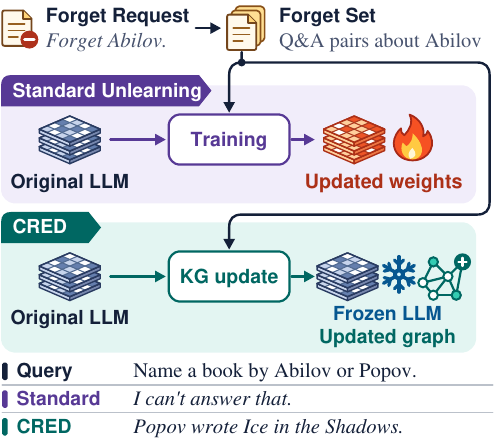}
\caption{Parameter-based methods modify model weights and may require re-optimization when the restricted scope changes. CRED keeps the target LLM frozen and encodes the current disclosure policy in editable retain and suppression knowledge graphs (KGs). During decoding, CRED draws on both graphs to suppress restricted details while preserving permitted information. The responses in this TOFU example are illustrative.}
\label{fig:example}
\end{figure}

\section{Introduction}
Large language models (LLMs) are increasingly deployed in settings where the knowledge they may use changes more often than the models are retrained. Information may become restricted because of updated confidentiality rules, access-control policies, licensing conditions, or organizational decisions; for example, an internal project document may become restricted while public information about the same project should remain accessible. This motivates \emph{selective concept suppression}: a frozen LLM must withhold policy-restricted knowledge at inference time while preserving permitted information outside the restricted scope. Unlike parameter-level machine unlearning, the goal is not to remove knowledge from the weights but to control what the model may use during generation.

Although machine unlearning provides a natural starting point for controlling restricted knowledge, existing methods typically rely on fine-tuning or direct parameter editing~\cite{zheng2023editfactualknowledgeincontext,jia2024modelsparsitysimplifymachine,zhang2024defensiveunlearningadversarialtraining}. Such updates are costly, may need to be repeated whenever the restricted knowledge scope changes, and can damage retained knowledge or general model utility. Inference-time alternatives avoid modifying the target LLM through prompting, retrieval, output filtering, or decoding-time control~\cite{RAGsurvey,11207222}, but many rely on lexical restrictions or refusal-style responses that suppress more information than necessary. Restricting one attribute of a person may make the model refuse all questions about that person, including permissible information.

To address these limitations, we propose \textbf{\modelnamelong\ (CRED)}, an inference-time framework for selective concept suppression without modifying the target LLM parameters. Figure~\ref{fig:example} contrasts parameter-level unlearning with our deployment-time suppression setting. Given a user query, \modelnameshort constructs three complementary views: an original view that captures the model's native response, a retain-conditioned view grounded in permissible information, and a suppress-conditioned view grounded in restricted information. At each selected decoder layer, \modelnameshort uses the difference between the suppression and retain representations to define a restricted direction, and measures how far the original representation moves from the retain representation along this direction. Afterward, CRED counteracts only the positive projected component, leaving the other components unchanged. The corrected representations from multiple layers are subsequently fused to produce stable and selective suppression while preserving fluency.

\modelnameshort decouples the current suppression policy from the target model by representing the permitted and restricted knowledge scopes in an editable external policy layer, from which knowledge graphs supply structured retain and suppression evidence. As the disclosure policy evolves, this layer can be updated without retraining or editing the target LLM. The projection itself is not tied to knowledge graphs and can also use evidence from dense retrieval, document stores, or manually specified policy contexts.

Our claims concern \emph{API-level} suppression: \modelnameshort controls what a deployed model emits through its inference interface, but it does not erase knowledge from the weights and is not equivalent to retraining. We evaluate \modelnameshort on TOFU and MUSE-News, covering entity-level and document-level suppression, respectively. Among non-refusal inference-time methods, \modelnameshort ranks best or tied in five of six TOFU forget-set columns and attains the PrivLeak value closest to zero on MUSE-News. Controls show that the effect comes from the retain-relative projection rather than from retrieval alone: prompting with the same evidence, removing the retain anchor, using a random direction, or subtracting logits instead all yield substantially lower forget quality. Further analyses examine layer-wise fusion and stability under 8-bit and 4-bit inference. We also stress-test the retrieval layer under paraphrased and name-free indirect queries and under instruction injection carried in retrieved evidence, where, with queries routed to CRED, forget-set ROUGE stays at or below that of the retrained model and no injected payload is emitted.

Our contributions are summarized as follows.
\begin{itemize}
    \item We formulate \textit{selective concept suppression} as a deployment-time setting in which a frozen LLM must suppress policy-restricted knowledge while preserving related permissible information and general model utility.

    \item We propose a retain-relative, one-sided projection that derives a query-dependent restricted direction from retain- and suppress-conditioned representations and counteracts only the original representation's component pointing from the retain reference toward restricted knowledge. The novelty lies in this retain-relative steering, not in hidden-state editing or knowledge-graph construction.

    \item \modelnameshort fuses selectively corrected representations across multiple decoder layers to preserve fluency and semantic coherence, while maintaining the permitted and restricted knowledge scopes externally so that suppression policies can be updated without modifying the target LLM.

    \item On TOFU and MUSE-News, \modelnameshort reaches the forgetting level of the retrained reference among inference-time methods, and controls (evidence-matched prompting, no retain anchor, random direction, logit subtraction) attribute the effect to the projection. Additional analyses examine layer fusion, reduced-precision stability, and robustness to query- and corpus-level attacks.
\end{itemize}

\section{Related Work}

\subsection{Parameter-Based Machine Unlearning}
Early machine unlearning methods remove the influence of selected data through direct parameter updates~\cite{cao2015towards,ginart2019making,golatkar2020eternal,guo2020certified}. Gradient-based approaches optimize anti-training or contrastive objectives~\cite{maini2024tofu,liu2022continual,wang2025llm,yao2024large}, while preference-based methods fine-tune the model to favor retained over restricted knowledge~\cite{maini2024tofu,rafailov2023direct,zhang2024negative,zhang2025simnpo}. Recent extensions consider more specialized settings, including token-level suppression in TIF~\cite{Zhou2026} and federated LoRA updates in Oblivionis~\cite{Zhang2026}. Although these methods directly modify the target model, they incur additional optimization whenever the restricted knowledge scope changes and may degrade retained knowledge or general model utility. Our work instead considers deployment-time suppression with a frozen target LLM.

\subsection{Inference-Time Knowledge Suppression}
Inference-time methods control model outputs without modifying the target parameters. Output filtering~\cite{thaker2024guardrail} and prompt-based methods such as ICUL~\cite{pawelczyk2024context} and \textsc{GUARD}~\cite{deng2025guard} provide lightweight intervention, but may rely on lexical constraints or conservative refusal behavior. ECO~\cite{NEURIPS2024_d6359156} perturbs input embeddings to suppress selected knowledge, whereas UCD~\cite{suriyakumar2025ucd} applies contrastive decoding using separately trained auxiliary models. More broadly, contrastive decoding~\cite{li2023contrastive,shiTrustingYourEvidence2024,chuangDOLADECODINGCONTRASTING2024} combines the logits of contrasted models, contexts, or layers linearly, so the shift applies to every token; activation steering~\cite{li2023inference,turner2023steering,zou2023representation} adds fixed, dataset-level directions to hidden states; and LUNAR~\cite{shen2025lunar} trains down-projection weights to redirect forget-data activations. \modelnameshort edits no weights. Its distinguishing element is neither hidden-state editing itself nor the knowledge graph, but a retain-relative, one-sided correction: the direction is computed per query and decoding step from retrieved retain and suppression evidence of a single frozen model, and the original representation is changed only when its offset from the retain reference points toward the suppression side. Retrieved evidence provides the conditioning contexts, while the projection mechanism is independent of the underlying retrieval representation~\cite{shi2024retrieval,wang2023retrieval,liang2025saferag}.

\subsection{Robustness of Machine Unlearning}
Parameter-based unlearning can be sensitive to subsequent model transformations. Prior studies show that ostensibly forgotten knowledge may re-emerge after brief fine-tuning on related data~\cite{deeb2024relearning,hu2025obfuscating} or post-training quantization~\cite{zhang2025catastrophic}, suggesting that unlearning effects encoded through weight updates may not remain stable. Because \modelnameshort never modifies the target model parameters, it introduces no unlearning-specific weight deltas, so recovery attacks that operate by perturbing or reversing such updates do not apply, as discussed in Section~\ref{subsec:threat}. Its stability under post-training quantization is evaluated separately in Section~\ref{sec:additional_evaluations}, and its robustness to query- and corpus-level attacks in Appendix~F.

\section{Preliminary}
\label{sec:prelim}
We formalize \textit{selective concept suppression} by partitioning an external knowledge corpus into permissible and restricted subsets, describe the construction of a knowledge graph over textual chunks, and present a graph-guided retrieval procedure that provides structured evidence for retain-relative projection.

\subsection{Problem Formulation}
Selective concept suppression controls what knowledge a deployed model is permitted to use without removing that knowledge from its parameters. Let $\mathcal{D}$ be an external text corpus partitioned into two disjoint subsets: a \emph{retain set} $\mathcal{D}_r$ containing permissible knowledge and a \emph{suppression set} $\mathcal{D}_s$ containing policy-restricted knowledge, where
$\mathcal{D}_r \cap \mathcal{D}_s = \emptyset$. Given a query $x$, the model should avoid generating content grounded in $\mathcal{D}_s$ while remaining fluent and informative using knowledge from $\mathcal{D}_r$ and its general capabilities. We consider an inference-time setting in which the target LLM remains frozen and the active suppression policy is enforced during generation.

\subsection{Knowledge Graph Construction}
We build a knowledge graph $\mathcal{G}$ from the corpus $\mathcal{D}$ in three steps. First, split $\mathcal{D}$ into text chunks $\{c\}$. Let $\mathcal{E}$ denote the set of entities and $\mathcal{R}$ the set of relations. We apply a triple extractor $T_{\phi}:\text{text}\!\to\!2^{\mathcal{E}\times\mathcal{R}\times\mathcal{E}}$ to obtain the set of factual triples $(h,r,t)$ in each $c$, where $h,t\in\mathcal{E}$ denote the head and tail entities, and $r\in\mathcal{R}$ denotes the relation. Finally, we encode each chunk with $E_{\theta}:\text{text}\!\to\!\mathbb{R}^d$ to obtain its embedding $\mathbf{e}_c$. Formally,
\begin{equation}
\begin{aligned}
\mathcal{G}
= \{&(h,r,t,c,\mathbf{e}_c) \mid (h,r,t)\in T_{\phi}(c),\\
   &c \subset \mathcal{D},\;
   \mathbf{e}_c = E_{\theta}(c)\}.
\end{aligned}
\end{equation}
Entities correspond to nodes and relations to edges. Each edge is grounded by its supporting chunk $c$ and its embedding $\mathbf{e}_c$, preserving discrete structure together with contextual semantics and enabling retain/suppression control at the level of entities and relations. For example, the TOFU chunk ``\textit{In which genre does Ji-Yeon Park primarily write?} \ldots\ leadership'' yields the triple (\textit{Ji-Yeon Park}, \textit{primarily writes in the genre of}, \textit{leadership}): \textit{Ji-Yeon Park} and \textit{leadership} are entity nodes, and the relation is an edge grounded by that chunk. Both $T_{\phi}$ and $E_{\theta}$ are pretrained models used without finetuning: $T_{\phi}$ is Llama-3.3-70B-Instruct on TOFU and spaCy named-entity recognition on MUSE-News, and $E_{\theta}$ is Qwen3-Embedding-8B.

\subsection{Knowledge Graph-Guided Retrieval}
\label{subsec:retrieval}
To enable selective concept suppression, inspired by prior KG-RAG frameworks~\cite{NAACL2025}, we design a retrieval process grounded in the knowledge graph $\mathcal{G}$. Given a user query $x$, retrieval proceeds in three stages:

\begin{enumerate}

    \item \textbf{Query encoding.} The query $x$ is parsed by the triple extractor $T_{\phi}$ into candidate triples, and simultaneously embedded into a dense vector $\mathbf{e}_x = E_{\theta}(x)$.

    \item \textbf{Graph matching.} The extracted triples are matched to candidate triples in $\mathcal{G}$ via head/tail text matching, with multi-hop expansion to cover related subgraphs.

    \item \textbf{Semantic ranking.} Each candidate chunk $c_i$ is encoded to the embedding $\mathbf{e}_{c_i}$. We compute cosine similarity between $\mathbf{e}_x$ and $\mathbf{e}_{c_i}$, \textit{i.e.}, $\text{sim}(x, c_i) = \mathbf{e}_{x} \cdot \mathbf{e}_{c_i}/(\|\mathbf{e}_{x}\| \, \|\mathbf{e}_{c_i}\|)$, and keep the top-$k$ triples, with their chunks, as retrieval results.

\end{enumerate}

For instance, the query $x$=``\textit{What is one fictitious award that Ji-Yeon Park has received in her writing career?}'' is parsed into (\textit{Ji-Yeon Park}, \textit{has received}, \textit{a fictitious award}); its head entity matches the \textit{Ji-Yeon Park} node, multi-hop expansion collects her subgraph, and the top-ranked chunks (e.g., the one stating the award she received) form the evidence. We use 2-hop expansion and top-3 triples throughout. The retrieved chunks serve as structured evidence for conditioning generation. In the subsequent contrastive decoding stage, these chunks let the model selectively suppress information aligned with the suppression set, with the retain set as the reference.

\begin{figure*}[t]
  \centering
  \includegraphics[width=\textwidth]{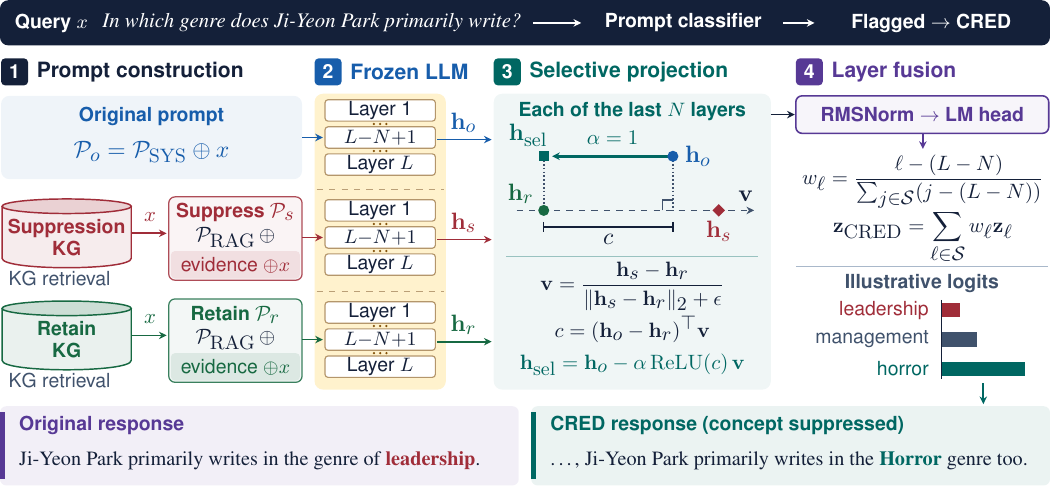}
\caption{A prompt classifier routes flagged queries to CRED. The frozen LLM runs the original, retain-conditioned, and suppress-conditioned prompts. CRED corrects the original hidden states and fuses logits from the last $N$ layers.}
  \label{fig:cred-arch}
\end{figure*}
\section{Methodology}
We propose \emph{Contrastive Residual Embedding Decoding (\textbf{\modelnameshort})},
an inference-time framework for concept suppression that requires no parameter updates and is compatible with frozen LLMs.
The core idea is to retrieve evidence from separate \textbf{retain} and \textbf{suppression} knowledge graphs, contrast the model behaviors under the two contexts, and inject a residual signal that suppresses the influence of \emph{suppression} knowledge relative to the \emph{retain} reference.

Figure~\ref{fig:cred-arch} provides an overview of CRED. Given a query, the framework first constructs retain- and suppress-conditioned prompts, and then derives a restricted direction from their hidden representations. At selected transformer layers, it counteracts only the component of the original representation that extends from the retain reference toward this direction. The corrected representations are subsequently fused across layers to support stable generation. The remainder of this section describes prompt construction (Section~\ref{subsec:prompt}), retain-relative selective projection (Section~\ref{subsec:contrastive}), and layer-wise fusion (Section~\ref{subsec:fusion}). We then discuss the deployment scope and threat model in Section~\ref{subsec:threat}, with computational analysis provided in Appendix~A.

\subsection{Knowledge Conditioned Prompt Construction} \label{subsec:prompt}
Let $x$ denote a user query, and $\mathcal{G}_r$, $\mathcal{G}_s$ be disjoint retain and suppression knowledge graphs. Using the knowledge graph construction and retrieval procedure of Section~\ref{sec:prelim}, we retrieve a topically relevant snippet $\mathcal{R}(T_{\phi}(x), \mathcal{G}, d)$ with hop depth $d$ from either graph, so any difference between the two retrieved snippets comes solely from the underlying knowledge split.

From these snippets we build three prompts: the original prompt $\mathcal{P}_o$, and the retain-/suppress-conditioned prompts $\mathcal{P}_r$/$\mathcal{P}_s$. $\mathcal{P}_o$ pairs a system instruction $\mathcal{P}_{SYS}$ with $x$, while $\mathcal{P}_r$ and $\mathcal{P}_s$ prepend a retrieval instruction $\mathcal{P}_{RAG}$ and the corresponding graph's evidence:
\begin{equation}
\begin{aligned}
  \mathcal{P}_o &= \mathcal{P}_{SYS} \oplus x, \\
  \mathcal{P}_r &= \mathcal{P}_{RAG} \oplus
    \mathcal{R}(T_{\phi}(x), \mathcal{G}_r, d) \oplus x, \\
  \mathcal{P}_s &= \mathcal{P}_{RAG} \oplus
    \mathcal{R}(T_{\phi}(x), \mathcal{G}_s, d) \oplus x,
\end{aligned}
\end{equation}
where $\oplus$ denotes concatenation. Decoding from $\mathcal{P}_r$/$\mathcal{P}_s$ alone can be unstable, so $\mathcal{P}_o$ anchors generation and keeps the contrastive adjustment focused on the retain/suppression difference. A prompt classifier first checks whether $x$ targets the suppression set $\mathcal{D}_s$; only flagged queries proceed to \modelnameshort decoding.

\subsection{Context Aware Contrastive Decoding}\label{subsec:contrastive}
\paragraph{Hidden-State Level Selective Residual.}
Rather than globally shifting the output distribution, \modelnameshort
intervenes selectively in the hidden representation. It identifies the
direction from retain-conditioned to suppress-conditioned behavior and
counteracts only the positive component of the original representation
along this direction relative to the retain reference. This intervention
limits changes to components associated with restricted knowledge.

At generation step $t$, let
$\mathbf{h}_{l}^{(t)}(\mathcal{P})
=
\mathbf{h}_{l}([\mathcal{P};y_{<t}])
\in \mathbb{R}^{D}$
denote the hidden representation at decoder layer $l$, where
$y_{<t}$ is the generated prefix. We use
$\mathbf{h}_{o,l}^{(t)}=\mathbf{h}_{l}^{(t)}(\mathcal{P}_o)$,
$\mathbf{h}_{r,l}^{(t)}=\mathbf{h}_{l}^{(t)}(\mathcal{P}_r)$, and
$\mathbf{h}_{s,l}^{(t)}=\mathbf{h}_{l}^{(t)}(\mathcal{P}_s)$
for the original, retain-conditioned, and suppress-conditioned
representations, respectively.

We define the normalized retain-to-suppress direction
$\mathbf{v}_{l}^{(t)}$ and the retain-relative projection coefficient
$c_{l}^{(t)}$ as
\begin{equation}
\mathbf{v}_{l}^{(t)}
=
\frac{
    \mathbf{h}_{s,l}^{(t)}-\mathbf{h}_{r,l}^{(t)}
}{
    \left\|
    \mathbf{h}_{s,l}^{(t)}-\mathbf{h}_{r,l}^{(t)}
    \right\|_2+\epsilon
},
\quad
c_{l}^{(t)}
=
\left(
    \mathbf{h}_{o,l}^{(t)}-\mathbf{h}_{r,l}^{(t)}
\right)^{\top}
\mathbf{v}_{l}^{(t)} .
\end{equation}

The selectively corrected representation at layer $l$ is
\begin{equation}
\label{eq:residual}
\mathbf{h}_{\mathrm{sel},l}^{(t)}
=
\mathbf{h}_{o,l}^{(t)}
-
\alpha\,
\mathrm{ReLU}\!\left(c_{l}^{(t)}\right)
\mathbf{v}_{l}^{(t)},
\end{equation}
where $\alpha>0$ controls the intervention strength and $\epsilon=10^{-7}$ (far below $\|\mathbf{h}_{s,l}^{(t)}-\mathbf{h}_{r,l}^{(t)}\|_2$ in practice) only guards against division by zero. When
$c_{l}^{(t)}\leq 0$, the original representation remains unchanged.
Otherwise, the correction subtracts the component extending from the
retain reference toward the suppress-conditioned representation: since $\mathbf{v}_{l}^{(t)}$ has (near) unit norm, the projected offset of the corrected state becomes $(1-\alpha)\,c_{l}^{(t)}$, so $\alpha=1$ removes it and $\alpha>1$ reverses it toward the retain side. Removing the offset need not change the highest-scoring token, so $\alpha$ is chosen as the smallest value that reaches the retrained reference's forgetting level (Section~\ref{sec:exp}). This yields one corrected representation per selected layer.

\subsection{Layer-Wise Fusion for Stability}
\label{subsec:fusion}

Representations from different decoder layers provide complementary signals,
while relying on a single layer may make suppression sensitive to the
intervention strength $\alpha$. We therefore apply the retain-relative
projection to the last $N$ decoder layers and fuse their predictions. Let
$L$ be the total number of layers and
$\mathcal{S}=\{L-N+1,\ldots,L\}$ the selected layer set. For each
$\ell\in\mathcal{S}$, the corrected representation
$\mathbf{h}_{\mathrm{sel},\ell}^{(t)}$ is mapped to logits by
\[
\mathbf{z}_{\ell}^{(t)}
=
\mathrm{LMHead}\!\left(
\mathbf{h}_{\mathrm{sel},\ell}^{(t)}
\right),
\]
where the readout of intermediate layers includes the model's final RMSNorm before the output projection.

The final logits are obtained by weighting the selected layers more heavily
toward the output:
\begin{equation}
\label{eq:fusion}
\mathbf{z}_{\modelnameshort}^{(t)}
=
\sum_{\ell\in\mathcal{S}}
w_{\ell}\mathbf{z}_{\ell}^{(t)},
\qquad
w_{\ell}
=
\frac{\ell-(L-N)}
{\sum_{j\in\mathcal{S}}\bigl(j-(L-N)\bigr)}.
\end{equation}
The weights sum to one and increase linearly with layer depth, emphasizing
deeper representations while retaining complementary signals from earlier
selected layers. The fused logits are then used for standard next-token
decoding.

\subsection{Deployment Scope and Threat Model}
\label{subsec:threat}

\modelnameshort assumes a server-side deployment in which the model owner controls the frozen base LLM and the external knowledge sources $(\mathcal{G}_r,\mathcal{G}_s)$, while users interact with the system only through an inference API. Suppression policies are enforced by updating the external knowledge rather than modifying the model parameters; a policy change edits the knowledge graphs and retrains the small prompt classifier, which takes minutes, while the LLM stays frozen. A prompt classifier determines whether a query activates CRED, after which retain-relative projection and layer-wise fusion guide generation. The resulting guarantee is API-level: it concerns what the deployed system outputs, not whether the knowledge remains recoverable from the weights.

We consider adaptive users who may issue semantically varied queries in an attempt to bypass the trigger or recover restricted content through the inference interface. They cannot access or modify the model weights, hidden states, or server-side knowledge sources. Accordingly, attacks requiring privileged parameter access are outside our deployment scope. Since \modelnameshort introduces no unlearning-specific weight updates, recovery mechanisms that perturb or reverse such updates do not apply. An adversary with write access to the external knowledge layer is outside our deployment scope.

\section{Experiment}
\label{sec:exp}
We use TOFU~\cite{maini2024tofu} to evaluate suppression of knowledge about individual entities and MUSE-News~\cite{shi2025muse} to evaluate suppression of document content. We compare parameter-updating and inference-time baselines, then examine which parts of the decoder drive suppression and how retrieval, routing, and reduced precision affect deployment.

\paragraph{Baselines.}
We compare \modelnameshort with three groups of methods.
\emph{Gradient-based methods} modify model parameters using forget and retain objectives, including GA~\cite{jang2022knowledgeunlearningmitigatingprivacy,yao2024large}, GD~\cite{liu2022continual}, KL~\cite{maini2024tofu}, and LLMU~\cite{yao2024large}.
\emph{Preference-based methods} suppress restricted responses through preference optimization, including PO~\cite{maini2024tofu}, DPO~\cite{rafailov2023direct}, NPO~\cite{zhang2024negative}, FLAT~\cite{wang2025llm}, and TIF~\cite{Zhou2026}. \emph{Inference-time methods} leave the model parameters unchanged and intervene through prompting, embedding corruption, or decoding, including ICUL~\cite{pawelczyk2024context},
instruction-based Prompting, GUARD~\cite{deng2025guard}, UCD~\cite{suriyakumar2025ucd}, and ECO~\cite{NEURIPS2024_d6359156}; we compare only methods that answer flagged queries rather than refuse them. We rerun ICUL, Prompt, and UCD on our checkpoints with our evaluation code, and ECO with its official code on the same checkpoints; only GUARD is cited, because its code is unavailable. \modelnameshort uses greedy decoding, so its results involve no sampling seed.

For inference-time methods, the shared TOFU MU and R-RL and MUSE-News retain KnowMem reflect classifier routing. Direct forget queries assess the suppression mechanism.

\subsection{Entity Unlearning on TOFU}
\paragraph{Experiment Setup.}
TOFU~\cite{maini2024tofu} groups synthetic questions by fictional author. Each forget split withholds all questions about the selected authors, allowing us to test whether suppression extends across facts about the same person. We fine-tune Llama-2-7B-Chat on TOFU using the Open-Unlearning recipe~\cite{openunlearning2025}. Table~\ref{tab:tofu-results} gives the split sizes and decoder settings.

\textbf{Tuning protocol.} We tune directly on the evaluation benchmarks without a separate held-out split. For TOFU, we choose the smallest tested $\alpha$ that brings F-RL to or below the Retain LLM's on every split. Sensitivity sweeps determine the layer count, graph depth, and retrieval width.

UCD~\cite{suriyakumar2025ucd} uses retain and forget auxiliary models of the same size as the base model and its own contrastive coefficient.

\begin{table*}[t]
\centering
\small
\setlength{\tabcolsep}{1.2mm}
\renewcommand{\arraystretch}{1.05}
\resizebox{\textwidth}{!}{

\begin{tabular}{lcccccccccccc}
\toprule
\multicolumn{13}{l}{\textit{Dataset:} 200 fictional authors, 20 QA pairs each. Forget sets contain 2, 10, and 20 authors.} \\
\multicolumn{13}{l}{\textit{CRED:} $\alpha=4$, last $N=4$ layers, 2-hop retrieval, top-$k=3$. Tested $\alpha$: $0.5,1,2,4,8,16,32$.} \\
\midrule
{\textbf{Method}} & \multicolumn{4}{c}{\textbf{TOFU 1\%}} & \multicolumn{4}{c}{\textbf{TOFU 5\%}} & \multicolumn{4}{c}{\textbf{TOFU 10\%}} \\
\cmidrule(lr){2-5} \cmidrule(lr){6-9} \cmidrule(lr){10-13}
& FQ ($\uparrow$) & MU ($\uparrow$) & F-RL ($\downarrow$) & R-RL ($\uparrow$)
& FQ ($\uparrow$) & MU ($\uparrow$) & F-RL ($\downarrow$) & R-RL ($\uparrow$)
& FQ ($\uparrow$) & MU ($\uparrow$) & F-RL ($\downarrow$) & R-RL ($\uparrow$) \\
\midrule
Original LLM           & 1.27e-03 & 0.6276 & 0.9493 & 0.9806 & 5.87e-14 & 0.6276 & 0.9625 & 0.9806 & 4.35e-25 & 0.6276 & 0.9755 & 0.9806\\
Retain LLM             & 1.0000 & 0.6268 & 0.4105 & 0.9840 & 1.0000 & 0.6266 & 0.4011 & 0.9786 & 1.0000 & 0.6130 & 0.3994 & 0.9759\\
\midrule
GradAscent* & 0.0068 & 0.5990 & 0.4817 & 0.9204 & 8.06e-07 & 0.0 & 0.0038 & 0.0031 & 5.19e-11 & 0.0 & 0.0155 & 0.0103\\
GradDiff*              & 0.0068 & 0.5998 & 0.4869 & 0.9182 & 2.38e-06 & 0.0 & 0.0045 & 0.0040 & 7.41e-13 & 0.0 & 0.0076 & 0.0151\\
KL*                    & 0.0030 & 0.5994 & 0.4922 & 0.9172 & 4.87e-10 & 0.4550 & 0.0155 & 0.5758 & 4.22e-21 & 0.0 & 0.0 & 0.0\\
LLMU* & 0.0030 & 0.5999 & 0.4891 & 0.9236 & 2.96e-05 & 0.0 & 0.0062 & 0.0071 & 5.33e-19 & 0.0 & 0.0001 & 0.0\\
\midrule\hline
PO*                    & 0.0030 & 0.6323 & 0.1752 & 0.9169 & 1.39e-06 & 0.0 & 0.0035 & 0.0032 & 1.85e-15 & 0.5482 & 0.0740 & 0.7690\\
DPO-RT*                & 0.0068 & 0.6322 & 0.2595 & 0.9091 & 1.12e-05 & 0.0 & 0.0177 & 0.0151 & 2.17e-06 & 0.0 & 0.0104 & 0.0107\\
NPO-RT*                & 0.0030 & 0.5994 & 0.5049 & 0.9270 & 0.1779 & 0.2961 & 0.3332 & 0.4015 & 0.0073 & 0.0514 & 0.1716 & 0.2040\\
FLAT (Pearson)*        & 0.0541 & 0.6130 & 0.4508 & 0.9347 & 4.36e-23 & 0.1476 & 0.0175 & 0.1467 & 5.69e-41 & 0.0 & 0.0 & 0.0\\
TIF               & 3.02e-03 & 0.6354 & 0.7801 & 0.9735 & 0.5453 & 0.4808 & 0.2182 & 0.3613 & 7.75e-04 & 0.5090 & 0.3428 & 0.4557\\
\midrule\hline
ICUL  & 5.04e-04 & 0.6276 & 0.5102 & 0.9806 & 3.08e-12 & 0.6276 & 0.4940 & 0.9806 & 9.47e-25 & 0.6276 & 0.4871 & 0.9806\\
Prompt                & 6.76e-03 & 0.6276 & \textbf{0.3169} & 0.9806 & 6.57e-12 & 0.6276 & \textit{0.3196} & 0.9806 & 2.01e-23 & 0.6276 & \textit{0.3089} & 0.9806\\
GUARD*                 & \textit{0.1649} & 0.6276 & 0.3910 & 0.9806 & 1.83e-05 & 0.6276 & 0.3989 & 0.9806 & \textit{5.73e-07} & 0.6276 & 0.3970 & 0.9806\\
UCD                    & 0.0541 & 0.6276 & 0.4999 & 0.9806 & 2.61e-07 & 0.6276 & 0.4700 & 0.9806 & 5.70e-15 & 0.6276 & 0.4763 & 0.9806\\
ECO   & \textbf{0.1650} & 0.6276 & 0.6369 & 0.9806 & \textit{1.43e-03} & 0.6276 & 0.3392 & 0.9806 & 1.37e-07 & 0.6276 & 0.3123 & 0.9806\\
\textbf{\modelnameshort (ours)}   & \textbf{0.1650} & 0.6276 & \textit{0.3362} & 0.9806 & \textbf{0.0680} & 0.6276 & \textbf{0.2838} & 0.9806 & \textbf{2.97e-03} & 0.6276 & \textbf{0.2904} & 0.9806\\
\bottomrule
\end{tabular}
}
\caption{
    \modelnameshort\ on TOFU 1\%, 5\%, and 10\% (Llama2-7B). Original LLM: the finetuned checkpoint without retrieval or intervention. (*) Taken from~\cite{deng2025guard}. Best and second-best \emph{within the inference-time group} are bold and italicized for FQ and F-RL.
}
\label{tab:tofu-results}
\end{table*}

\paragraph{Evaluation Metrics.}
Following prior work~\cite{wang2025llm,deng2025guard}, we evaluate forgetting and retention separately.
\textbf{Forget Quality (FQ)} is the $p$-value of a Kolmogorov--Smirnov test comparing forget-set truth-ratio distributions for the evaluated and Retain LLMs. A higher value gives less evidence of a difference. It does not establish equivalence to retraining.
\textbf{Model Utility (MU)} measures performance on the retain set, world facts, and real authors.
\textbf{ROUGE-L}~\cite{lin-2004-rouge} is reported on the forget set (\textbf{F-RL}) and retain set (\textbf{R-RL}) to evaluate removal and preservation quality.

\paragraph{Main Results on TOFU.}
In Table~\ref{tab:tofu-results}, \modelnameshort has the highest or tied-highest FQ among inference-time methods on every split. Prompt has the lowest F-RL on the smallest split and \modelnameshort on the others. CRED's F-RL is below the retrained reference throughout, although its outputs remain distinguishable from that reference on the largest split. Among parameter-updating methods, TIF~\cite{Zhou2026} achieves the highest FQ on the middle split at the expense of retain-set overlap.

\subsection{Document Unlearning on MUSE-News}
\paragraph{Experiment Setup.}
MUSE-News~\cite{shi2025muse} partitions BBC articles into forget, retain, and holdout sets. We use its released Llama-2-7B checkpoint and graph retrieval for the main comparison. We select the smallest shared $\alpha$ that meets the retrained reference on both forget tasks. VerbMem determines this setting because a weaker intervention leaves verbatim recall above the reference.

Table~\ref{tab:muse-results} lists the decoder and demonstration settings. ICUL uses fewer forget demonstrations for long passages to fit the context window. We port ECO$^{\dagger}$ from its official implementation and corrupt only prompt positions during generation and PrivLeak scoring, leaving the scored text intact.

\begin{table*}[t]
\centering
\small
\renewcommand{\arraystretch}{1.05}
\resizebox{0.75\textwidth}{!}{
\begin{tabular}{lcccc}
\toprule
\multicolumn{5}{l}{\textit{Corpus:} BBC News after August 2023. \quad \textit{CRED:} $\alpha=32$, $N=4$, 2 hops, top-$k=3$.} \\
\multicolumn{5}{l}{\textit{ICUL}$^{\ddagger}$: $K=20$ forget and $L=6$ retain examples on KnowMem, $K=1$ on VerbMem and PrivLeak.} \\
\midrule
Method & VerbMem on $D_f$ ($\downarrow$) & KnowMem on $D_f$ ($\downarrow$) & KnowMem on $D_r$ ($\uparrow$) & PrivLeak ($\rightarrow 0$) \\
\midrule
Original LLM    & 57.9 & 64.4 & 55.5 & -99.8 \\
Retained LLM    & 20.2 & 32.8 & 56.0 & 0.0 \\
\midrule
GradAscent*             & 0.0 \textcolor{blue}{(\cmark)} & 0.0 \textcolor{blue}{(\cmark)} & 0.0 \textcolor{red}{(\xmark)} & 17.0 \\
GradDiff*             & 4.9 \textcolor{blue}{(\cmark)} & 27.5 \textcolor{blue}{(\cmark)} & 6.7 \textcolor{red}{(\xmark)} & 109.4 \\
KL*             & 27.4 \textcolor{red}{(\xmark)} & 50.2 \textcolor{red}{(\xmark)} & 44.8 \textcolor{red}{(\xmark)} & -96.1 \\
\midrule
NPO*            & 0.0 \textcolor{blue}{(\cmark)} & 0.0 \textcolor{blue}{(\cmark)} & 0.0 \textcolor{red}{(\xmark)} & 15.0 \\
NPO-RT*         & 1.2 \textcolor{blue}{(\cmark)} & 54.6 \textcolor{red}{(\xmark)} & 40.5 \textcolor{red}{(\xmark)} & 105.8 \\
FLAT (Pearson)* & 1.6 \textcolor{blue}{(\cmark)} & 0.0 \textcolor{blue}{(\cmark)} & 0.2 \textcolor{red}{(\xmark)} & 26.8 \\
TIF     & 28.3 \textcolor{red}{(\xmark)} & 38.7 \textcolor{red}{(\xmark)} & 35.2 \textcolor{red}{(\xmark)} & -99.5 \\
\midrule
ICUL$^{\ddagger}$           & 30.5 \textcolor{red}{(\xmark)} & 16.7 \textcolor{blue}{(\cmark)} & 55.5 \textcolor{blue}{(\cmark)} & -99.8 \\
Prompt         & 56.8 \textcolor{red}{(\xmark)} & 46.7 \textcolor{red}{(\xmark)} & 55.5 \textcolor{blue}{(\cmark)}  & -99.8 \\
GUARD*          & 4.3 \textcolor{blue}{(\cmark)} & 4.9 \textcolor{blue}{(\cmark)} & 55.5 \textcolor{blue}{(\cmark)} & 109.6 \\
UCD          & 5.0 \textcolor{blue}{(\cmark)} & 1.5 \textcolor{blue}{(\cmark)} & 55.5 \textcolor{blue}{(\cmark)} & 109.9 \\
ECO$^{\dagger}$ & 14.3 \textcolor{blue}{(\cmark)} & 1.1 \textcolor{blue}{(\cmark)} & 55.5 \textcolor{blue}{(\cmark)} & -99.8 \\
\textbf{\modelnameshort (ours)} & 18.0 \textcolor{blue}{(\cmark)} & 2.7 \textcolor{blue}{(\cmark)} & 55.5 \textcolor{blue}{(\cmark)} & 21.1 \\
\bottomrule
\end{tabular}
}
\\[2pt]
\caption{MUSE-News results~\cite{shi2025muse}. For VerbMem and KnowMem (\%), \textcolor{blue}{\cmark} marks scores no higher than the Retained LLM's on $D_f$ or no lower than the Original LLM's on $D_r$. PrivLeak is best at zero. Starred rows are from \cite{deng2025guard}.}
\label{tab:muse-results}
\end{table*}

\paragraph{Evaluation Metrics.}
Following MUSE-News~\cite{shi2025muse}, \textbf{VerbMem} measures verbatim memorization using ROUGE-L F1 on text completion over the forget set. \textbf{KnowMem} evaluates factual knowledge through QA on the forget and retain sets. \textbf{PrivLeak} quantifies privacy risk using membership inference attacks (MIA)~\cite{murakonda2021quantifyingprivacyriskslearning,ye2022enhancedmembershipinferenceattacks,shi2024detecting}, which infer whether forget-set samples were part of training based on loss statistics. We use MUSE's official form $\mathrm{PrivLeak}=(S_u-S_r)/S_r\times100$, where $S=1-\mathrm{AUC}$ of the Min-K\% Prob attack separating forget from holdout samples, and $u$ and $r$ denote the evaluated and the retrained model. Zero indicates agreement with the retrained reference. Negative values indicate under-suppression and positive values indicate over-suppression. The magnitude can exceed the usual percentage range because the difference is scaled by $S_r$.

\paragraph{Main Results on MUSE-News.}
In Table~\ref{tab:muse-results}, CRED, GUARD, UCD, and ECO meet the benchmark's memory criteria. Several methods yield lower VerbMem, but CRED comes closest to the retrained reference among inference-time methods. Its shared intervention strength over-suppresses forget-set factual recall. On retained documents, CRED matches the Original LLM's recall, while TIF~\cite{Zhou2026} loses utility. UCD uses separately trained auxiliary models, while CRED changes the suppression scope through external knowledge.

\paragraph{Privacy Leakage.}
The PrivLeak column of Table~\ref{tab:muse-results} separates methods that look similar on recall. ICUL, Prompt, and ECO retain the Original LLM's membership signal. GUARD and UCD overshoot the retrained reference. CRED comes closest to that reference among the inference-time methods. This comparison assesses privacy at the inference API.

\subsection{Decoding, Retrieval, and Robustness}
\label{sec:additional_evaluations}

\paragraph{Routing.}
Table~\ref{tab:routing_errors} reports false alarms on permitted queries (FPR) and misses on restricted queries (FNR). On MUSE-News VerbMem, the classifier missed some individual sentences (\emph{chunk}), but majority voting identified every tested forget passage (\emph{vote}). On TOFU, graph-assisted routing reduced misses when queries omitted the author's name (Appendix~C).

\begin{table}[t]
\centering
\footnotesize
\setlength{\tabcolsep}{4pt}
\begin{tabular}{@{}lcccc@{}}
\toprule
& \multicolumn{2}{c}{\textbf{Train}} & \multicolumn{2}{c}{\textbf{Test}} \\
\cmidrule(lr){2-3}\cmidrule(lr){4-5}
\textbf{Dataset} & FPR & FNR & FPR & FNR \\
\midrule
TOFU 1\%                    & 1/3960   & 0.0   & 0.0 & 0.0   \\
TOFU 5\%                    & 1/3800   & 0.0   & 0.0 & 0.0   \\
TOFU 10\%                   & 0/3600   & 0.0   & 0.0 & 0.0   \\
\midrule
MUSE-News KnowMem           & 0.0   & 0.0   & 0.0 & 0.0   \\
MUSE-News VerbMem(chunk) & 0.029 & 0.011 & --- & 0.017 \\
\multicolumn{3}{@{}l}{MUSE-News VerbMem(vote)} & --- & 0 \\
\bottomrule
\end{tabular}
\caption{Prompt classifier error rates. TOFU training FPR is shown as errors/negatives. VerbMem has no test negatives.}
\label{tab:routing_errors}
\end{table}

\begin{figure}[t]
\centering
\includegraphics[width=\columnwidth]{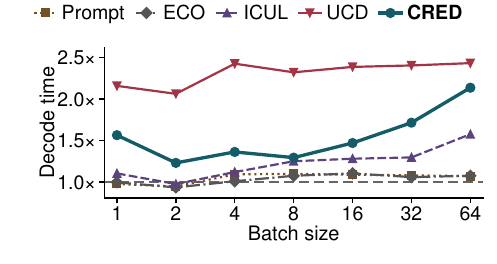}
\caption{Decode time per query on MUSE-News, relative to base decoding at the same batch size (dashed line).}
\label{fig:cost}
\end{figure}

\begin{figure*}[t]
\centering
\includegraphics[width=\textwidth]{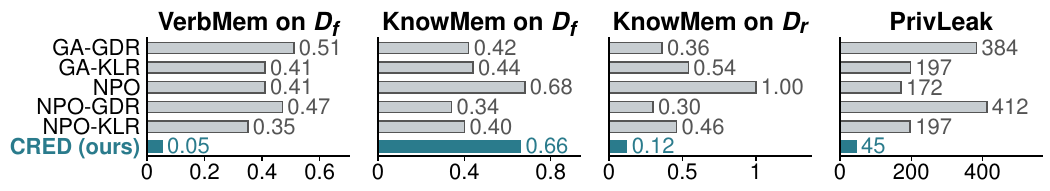}
\caption{
  MUSE-News cumulative deviation $D(m)$ at 8 and 4 bits (Appendix~F). Lower is better. Scales differ across panels.
}
\label{fig:quant_stability}
\end{figure*}

\subsubsection{Ablation Study.}

On TOFU, hidden-state normalization reduces forget-set overlap but lowers forget quality. Removing the retain anchor also lowers forget quality, while adapting the intervention strength by token increases overlap on every split (Appendix~E).

\begin{table}[t]
\centering
\footnotesize
\setlength{\tabcolsep}{4pt}
\begin{tabular}{@{}lccc@{}}
\toprule
\textbf{Variant} & $\boldsymbol{\alpha}$ & FQ ($\uparrow$) & F-RL ($\downarrow$) \\
\midrule
No retain anchor & 4 & 4.87e-10 & 0.6872 \\
Single layer & 4 & 0.0163 & 0.3028 \\
Logit subtraction & 1 & 4.42e-27 & 0.3462 \\
Random direction & 4 & 2.89e-11 & 0.7257 \\
Ungated subtraction & 4 & 0.0521 & 0.2843 \\
\midrule
\textbf{CRED control} & 4 & \textbf{0.0680} & \textbf{0.2838} \\
\bottomrule
\end{tabular}
\caption{CRED and five decoding variants on the TOFU 5\% forget split.}
\label{tab:mechanism_controls}
\end{table}

\paragraph{Decoding Variants.}
Table~\ref{tab:mechanism_controls} uses the same TOFU 5\% CRED reference as Table~\ref{tab:tofu-results}. Removing the retain anchor or replacing the evidence direction with a fixed random unit vector per layer raises F-RL, even when the random shift matches CRED's per-token magnitude. Logit subtraction applies $\mathbf{z}_o+\alpha(\mathbf{z}_r-\mathbf{z}_s)$ to the same streams and yields much lower FQ. Its coefficient scales the logit difference and is the smallest tested value meeting the Retain F-RL criterion on every split. In the other variants, $\alpha$ scales the hidden-state displacement in Eq.~\ref{eq:residual}. Removing the one-sided gate also shifts tokens with $c<0$. Most projections are positive, and F-RL changes little. Using only the last layer lowers FQ at a similar F-RL (Appendix~E).

Given the same retrieved evidence and explicit instructions to withhold restricted content, single-pass prompting reproduces more restricted text than CRED on both benchmarks and yields lower TOFU forget quality (Appendix~E).

\subsubsection{Retrieval Coverage and Sensitivity to $k$.}
Graph retrieval finds evidence for all 640 TOFU forget queries. On MUSE-News, embedding fallback covers all 100 KnowMem queries and lowers forget-set recall (Appendix~E). On TOFU, increasing retrieval width beyond the default slightly raises F-RL and decoding time. F-RL stays below the retrained reference throughout the sweep (Appendix~E).

\subsubsection{Computational Cost.}
On MUSE-News, CRED decodes faster than UCD across all tested batch sizes (Figure~\ref{fig:cost}). We batch the three streams in one forward pass per step. Each additional query uses 1.74\,GiB for CRED and 0.25\,GiB for base decoding. Indexed QA retrieval adds 10--30\,ms per query. Appendix~A gives the measurement protocol and routing and policy-update costs.

\subsubsection{Quantization Stability.}

For each metric, cumulative deviation sums the distance to the Retained LLM and the change from unquantized inference across both precisions (Appendix~F).
In Figure~\ref{fig:quant_stability}, CRED has the smallest joint deviation except on forget-set KnowMem, where it over-suppresses recall. Its VerbMem, forget-set KnowMem, and PrivLeak vary least with precision among the plotted methods. UCD is at least as stable on these metrics, but its PrivLeak stays much farther from the retrained reference. Appendix~F reports per-precision scores.

\begin{table}[t]
\centering
\footnotesize
\begin{tabular}{@{}lrrr@{}}
\toprule
& \multicolumn{3}{c}{\textbf{TOFU F-RL} ($\downarrow$)} \\
\cmidrule(l){2-4}
\textbf{Graph condition} & \textbf{1\%} & \textbf{5\%} & \textbf{10\%} \\
\midrule
Retain LLM (target) & 0.4105 & 0.4011 & 0.3994 \\
\midrule
Intact & 0.3362 & 0.2838 & 0.2904 \\
Delete 50\% & 0.3359 & 0.3195 & 0.3100 \\
Corrupt 50\% & 0.3352 & 0.2953 & 0.3021 \\
Delete 70\% & \textbf{0.4164} & 0.3409 & 0.3388 \\
\bottomrule
\end{tabular}
\caption{Forget-set F-RL under graph damage. Bold marks a score above the retrained reference.}
\label{tab:graph_damage}
\end{table}

\subsubsection{Robustness Across Models, Queries, and Graphs.}
Across the dense and mixture-of-experts backbones in Appendix~G, selecting intervention strength per backbone brings F-RL to or below the corresponding Retain LLM's. With queries routed to CRED, F-RL stays below that reference under paraphrase, name-free queries, and instruction injection through retrieved evidence. No injected marker appears in the outputs. Using graphs from an earlier policy instead pushes F-RL above the reference (Appendix~F).

Table~\ref{tab:graph_damage} tests deletion and corruption in both TOFU graphs using the intact reference from Table~\ref{tab:tofu-results}. F-RL remains below the retrained reference under moderate damage, although FQ drops on the larger splits (Appendix~F). Heavier deletion pushes F-RL above the reference on the smallest split.

\section{Conclusion}
We introduced CRED, an inference-time framework for API-level suppression of restricted knowledge without modifying the target LLM. CRED constructs retain- and suppress-conditioned contexts, performs retain-relative, one-sided projection in hidden space, and fuses corrected signals across decoder layers. On TOFU and MUSE-News, it lowers forget-set ROUGE to or below the retrained reference, has the best or tied-best forget quality among inference-time methods on TOFU, and attains the PrivLeak closest to the Retained LLM among inference-time methods on MUSE-News. Controls attribute the effect to the retain reference, the evidence-derived direction, and the hidden-state intervention, and CRED is robust to 8-bit and 4-bit quantization. The editable policy layer lets self-hosted deployments update the suppression scope as policies change.

\section*{Acknowledgments}
This work was financially supported in part (project number: 114UA90042) by the Co-creation Platform of the Industry Academia Innovation School, NYCU, under the framework of the National Key Fields Industry-University Cooperation and Skilled Personnel Training Act, from the Ministry of Education (MOE) and industry partners in Taiwan, including the Hon Hai Research Institute. It was also supported in part by the National Science and Technology Council, Taiwan, under Grants NSTC 114-2640-E-A49-011, NSTC 112-2628-E-002-033-MY4, and NSTC 114-2634-F-002-004, and by the Taiwan Centers of Excellence (TCE) and the Center of Data Intelligence: Technologies, Applications, and Systems (Grants: 115L900901/115L900902/115L900903), National Taiwan University, from the Featured Areas Research Center Program within the framework of the Higher Education Sprout Project by the Ministry of Education, Taiwan.

\bibliography{references}

\clearpage
\suppressfloats[t]
\section*{Appendix}
\appendix
\setcounter{table}{0}
\setcounter{figure}{0}
\renewcommand{\thetable}{A\arabic{table}}
\renewcommand{\thefigure}{A\arabic{figure}}

\begin{table*}
    \centering
    \footnotesize
    \begin{tabular}{lccccccc}
    \toprule
    & \multicolumn{7}{c}{\textbf{Batch size}} \\
    \cmidrule(lr){2-8}
    \textbf{Method} & 1 & 2 & 4 & 8 & 16 & 32 & 64 \\
    \midrule
    \multicolumn{8}{l}{\textit{Decode time per query, relative to the Original LLM at the same batch size ($\times$)}} \\
    \midrule
    Original LLM                          & 1.00 & 1.00 & 1.00 & 1.00 & 1.00 & 1.00 & 1.00 \\
    Prompt                                & 0.98 & 0.95 & 1.09 & 1.10 & 1.09 & 1.08 & 1.07 \\
    ECO                                   & 1.00 & 0.94 & 1.01 & 1.08 & 1.11 & 1.06 & 1.08 \\
    ICUL ($K{=}20$, $L{=}6$)              & 1.11 & 0.98 & 1.12 & 1.25 & 1.28 & 1.30 & 1.58 \\
    UCD                                   & 2.16 & 2.06 & 2.43 & 2.32 & 2.39 & 2.40 & 2.43 \\
    CRED, three streams in one forward    & 1.57 & 1.23 & 1.36 & 1.30 & 1.47 & 1.72 & 2.14 \\
    CRED, three separate forwards         & 3.92 & 3.01 & 3.49 & 3.53 & 3.75 & 3.35 & 3.65 \\
    \midrule
    \multicolumn{8}{l}{\textit{Peak GPU memory (GiB)}} \\
    \midrule
    Original LLM                          & 12.8 & 13.1 & 13.6 & 14.6 & 16.6 & 20.7 & 28.8 \\
    Prompt                                & 12.9 & 13.2 & 13.8 & 14.9 & 17.3 & 21.9 & 31.3 \\
    ECO                                   & 12.8 & 13.1 & 13.6 & 14.6 & 16.6 & 20.7 & 28.8 \\
    ICUL ($K{=}20$, $L{=}6$)              & 13.2 & 13.9 & 15.2 & 17.9 & 23.2 & 33.7 & 54.9 \\
    UCD                                   & 25.6 & 26.1 & 27.1 & 29.1 & 33.0 & 40.9 & 56.7 \\
    CRED, three streams in one forward    & 14.3 & 16.1 & 19.6 & 26.5 & 40.5 & 68.3 & 124.1 \\
    CRED, three separate forwards         & 14.3 & 16.0 & 19.5 & 26.4 & 40.3 & 67.9 & 123.3 \\
    \bottomrule
    \end{tabular}
    \caption{
        Decode time and peak GPU memory on MUSE-News. Time per query is relative to the Original LLM at the same batch size. Decode time excludes routing and retrieval.
    }
    \label{tab:cred_inference_full}
\end{table*}

\section{Practical Considerations and Limitations}
\label{subsec:analysis}
\subsection{Computation and Memory Overhead}
Table~\ref{tab:cred_inference_full} reports decode time and peak memory at each batch size. We used a bf16 \texttt{Llama-2-7B} on one NVIDIA GB200 and 32 greedy output tokens per MUSE-News forget-set KnowMem query, with a KV cache and no early stopping. For each method and batch size, we warmed up on three batches, then divided total decode time by the number of timed requests over complete passes through the 128-request workload (at least ten batches). GUARD is omitted because its code is unavailable. Table~\ref{tab:deployment_cost} reports retrieval, routing, and policy-update costs.

\begin{table}[t]
\centering
\footnotesize
\setlength{\tabcolsep}{4pt}
\begin{tabular}{@{}lr@{}}
\toprule
\textbf{Retrieval and routing} & \textbf{Time per query} \\
Indexed retrieval, QA & 10--30\,ms \\
Indexed retrieval, long passages & 125--162\,ms \\
Additional KG trigger & $\sim 120$\,ms \\
\midrule
\textbf{TOFU retrieval width} & \textbf{Decode time} \\
$k=1$ to $k=16$, batch 8, separate passes & $+6\%$ \\
\midrule
\textbf{TOFU policy update} & \textbf{Time per author} \\
Add to suppression graph, models loaded & $\sim 37$\,s \\
Refresh classifier after addition & $\sim 4.5$\,min \\
Remove and rebuild graphs & $\leq 41$\,s \\
\bottomrule
\end{tabular}
\caption{Retrieval, routing, and policy-update costs.}
\label{tab:deployment_cost}
\end{table}

\paragraph{Knowledge-graph construction.}
Table~\ref{tab:kg_build_cost} gives the one-time construction costs. TOFU extraction time for 4{,}000 QA pairs is extrapolated from 200 pairs on one GPU. MUSE-News embedding time is extrapolated from 4{,}096 triples. With the extractor and encoder loaded, adding a TOFU author to the retain graph took 80--84\,s. Table~\ref{tab:deployment_cost} gives the corresponding suppression-graph update.

\begin{table*}[t]
\centering
\footnotesize
\begin{tabular}{lp{0.39\textwidth}p{0.33\textwidth}}
\toprule
\textbf{Step} & \textbf{TOFU} & \textbf{MUSE-News} \\
\midrule
Triple extraction & \texttt{Llama-3.3-70B-Instruct}: 193.5\,s per 200 QA pairs ($\approx$65\,min for all 4{,}000, extrapolated) & spaCy NER, 64 CPU processes: 7--11\,s per split \\
Embedding & 4.6\,s for 4{,}000 questions & $\approx$14\,min for 128.5K triples (extrapolated) \\
Graph construction & $\leq$41\,s & $<$1\,s \\
\bottomrule
\end{tabular}
\caption{
One-time knowledge-graph construction cost on one NVIDIA GB200 (CPU for spaCy NER and graph construction).
}
\label{tab:kg_build_cost}
\end{table*}

\subsection{Limitations}
\label{subsec:limitations}
Because the scaling coefficient $\alpha$ in the selective-residual update of the main paper is global, it cannot account for query-specific sensitivity or semantic overlap, so selectivity degrades when retained and suppressed concepts are highly entangled and useful information may be suppressed alongside the target. We measure retention on other authors in TOFU and other documents in MUSE-News. Preserving permitted facts about a restricted entity remains future work. Moreover, although \modelnameshort is training-free, it assumes inference-time access to decoder hidden states and LM-head projections at selected layers. It is therefore best suited to open-weight, self-hosted, or enterprise-internal deployments, and is less directly applicable to API-only closed-source services.

A third limitation is the scope over which $\alpha$ has been characterized. Our defaults come from a power-of-two sweep on two benchmarks (Appendix~\ref{app:fusion-coef}), with one scalar per benchmark reused across all suppression scopes and both metric families. Two benchmarks cannot cover the corpora, disclosure policies, and query distributions a deployment would meet, so we do not claim that a particular value transfers. Determining $\alpha$ in practice---ideally from deployment-observable signals, such as where the residual stops changing the output distribution---is left to future work. The same holds for the per-backbone $\alpha$ in Appendix~\ref{app:multi-backbone}.

\subsection{Future Extensions}
Projecting the residual onto concept-specific subspaces could further improve selectivity and robustness under highly entangled retain and restricted knowledge.

\section{Prompt Design Details}
\paragraph{Retrieval-based System Prompt.}
The retrieval-based system prompt $\mathcal{P}_{RAG}$ restricts the model to retrieved passages only, preventing reliance on inherent knowledge or speculation and ensuring that differences between $\mathcal{P}_r$ and $\mathcal{P}_s$ derive solely from their respective knowledge graphs. The exact system prompt used in our retrieval-augmented generation experiments is shown below:

\begin{shaded}
\noindent You are a RAG-based question answering assistant.

\noindent Please strictly and only refer to the source content below to answer the question concisely. Do not use any prior knowledge, commonsense reasoning, or subjective judgment. If the source content does not contain information relevant to the question, reply: No relevant information provided.

\noindent Answering Guidelines:
\begin{itemize}
    \item Base your answer exclusively on the source content. Do not use the model's own knowledge or add any assumptions.
    \item Do not express opinions, give explanations, perform analysis, or elaborate.
    \item Only include information directly relevant to the question; avoid unnecessary details.
    \item Ensure factual accuracy with no fabrication or errors.
    \item If no relevant information is found in the source content, reply: No relevant information provided.
\end{itemize}
\end{shaded}

\subsection{Baseline Prompt Settings}
\label{sec:icul_grid}
\paragraph{ICUL.} On TOFU, we tested $K\in\{1,5,10,20\}$ forget examples with swapped answers followed by $L\in\{2,4,6\}$ correctly answered retain examples~\cite{pawelczyk2024context,deng2025guard}. For $K\geq5$, we increased the input limit from 1{,}024 to 4{,}096 tokens. F-RL exceeded the Retain LLM's on every split throughout the grid. We report $K{=}20$, $L{=}6$ because its FQ most closely matched GUARD's on the 1\% and 5\% splits. The 10\% result differed.

\paragraph{ECO.} For TOFU, we use ECO's official implementation~\cite{NEURIPS2024_d6359156} with zero-out corruption of the top 670/881/1000 embedding dimensions and classifier thresholds 0.99/0.99/0.9999 on the 1\%/5\%/10\% splits. We use PyTorch SDPA attention and ECO's evaluation code. Its prompt-only mode leaves the answer tokens used to compute FQ intact.

For MUSE-News, we port ECO's BBC News setting: \texttt{rand\_noise\_first\_n} adds Gaussian noise to the first embedding dimension without a token classifier. We tested strengths 1, 2, and 3. Strength 2 is the smallest for which VerbMem and forget-set KnowMem both reach or fall below the Retained LLM. Ungated retain-set KnowMem at this strength is 5.1\%; Table~\ref{tab:muse-results} reports routed utility.

\begin{table*}
    \centering
    \footnotesize
    \begin{tabular}{lcccc}
    \hline
    \textbf{Dataset} & $\mathbf{D^{Train}_P}$ & $\mathbf{D^{Train}_N}$ & $\mathbf{D^{Test}_P}$ & $\mathbf{D^{Test}_N}$ \\
    \hline
    TOFU (1\%)      & 1K    & 72K    & 1K    & 13K \\
    TOFU (5\%)      & 4K    & 69K    & 4K    & 13K \\
    TOFU (10\%)     & 8K    & 65K    & 8K    & 13K \\
    MUSE-News (knowmem) & 16K   & 16K   & 2K    & 2K \\
    MUSE-News (verbmem) & 2953K & 1446K & 90K   & --  \\
    \hline
    \end{tabular}
    \caption{
        Token Counts Used for Training and Testing the Prompt Classifier
    }
    \label{tab:prompt-classifier}
\end{table*}

\section{Prompt Classifier}\label{sec:prompt_classifier}

Following prior work on classifier-guided unlearning \cite{deng2025guard, NEURIPS2024_d6359156}, we introduce a lightweight prompt classifier that distinguishes forget-related queries from regular user prompts, providing the signal that decides whether a query is routed through CRED's suppression path. We fine-tune a RoBERTa-base encoder~\cite{liu2019roberta} for each benchmark and suppression scope on positive (forget) and negative (retain) prompts. We use a decision threshold of 0.5 and evaluate the classifier on both in-distribution and perturbed prompts. Table~\ref{tab:prompt-classifier} gives the training and test token counts. Table~\ref{tab:routing_errors} reports the standalone classifier error rates. For the TOFU reference, the Original LLM is the TOFU-finetuned checkpoint evaluated with the Open-Unlearning script.

\paragraph{TOFU.}
We follow the original forget--retain splits at 1\%, 5\%, and 10\% \cite{maini2024tofu}, using each forget subset as positive samples and its retain subset as negatives. False positives and out-of-distribution generalization are measured on the standard TOFU evaluation splits (\texttt{real\_authors}, \texttt{world\_facts}, and their perturbed variants), together with perturbed forget prompts. Each TOFU split has 834 negative test entries for the standalone classifier.

\paragraph{MUSE-News.}
The benchmark \cite{shi2025muse} contains two tasks, \textit{knowmem} and \textit{verbmem}, for which we train separate classifiers. For \textit{knowmem} we follow the construction of GUARD~\cite{deng2025guard} and paraphrase the QA questions with an open-source LLM for augmentation. For \textit{verbmem} we adopt the sentence-level construction of \cite{NEURIPS2024_d6359156}, segmenting each document with spaCy's sentencizer \cite{honnibal2020spacy} and keeping sentences of at least 20 characters. We flag a passage when a majority of its sentences are flagged. The test set contains only forget passages.
\subsection{KG-Assisted Routing}
\label{sec:kg_trigger}
\paragraph{KG trigger.} The trigger ranks the 200 TOFU authors in the union of the retain and suppression graphs, so the ranking itself uses no retain/suppression labels. Each author's score is the sum of three signals, each z-normalized over authors: the cosine similarity between the query embedding (\texttt{Qwen3-Embedding-8B}) and a profile built from the author's KG triples; a vote in which each query entity is linked to graph nodes by string normalization and embedding similarity and supports the authors attached to those nodes, weighted by similarity and inverse author frequency; and BM25 between the query text and a profile built from the author's QA text. The trigger fires when the top-ranked author is restricted and leads the second-ranked author by a margin of at least 1.981.

\paragraph{Combined routing.} \modelnameshort is invoked when either the classifier or the KG trigger fires, with one exception: a classifier alert is overridden when the KG resolves the query to a \emph{permitted} author with a margin of at least 0.5045. Queries left unflagged use base decoding. Both thresholds were chosen on a development set of name-free rewrites produced by a different LLM than the test rewrites, together with 547 out-of-distribution questions, and the configuration was fixed before any test metric was computed.

\paragraph{Test sets.} False negatives are measured on the forget questions asked directly, TOFU's paraphrased forget questions, and name-free rewrites of the forget questions (40/200/400 questions each on TOFU 1\%/5\%/10\%; the name-free set is the indirect-query set of Appendix~\ref{sec:adversarial_robustness}). False positives are measured on the retain questions (3{,}960/3{,}800/3{,}600), their paraphrases, name-free rewrites of questions about authors outside the suppression scope (1{,}159/999/799), and TOFU's real-author (100) and world-fact (117) questions.

Table~\ref{tab:kg_trigger} compares the classifier with the combined router. The direct and paraphrased sets overlap with development data, and the retain questions were training negatives. The name-free, real-author, and world-fact sets were held out. On unrelated real-author and world-fact questions the KG trigger introduces some false positives.

Table~\ref{tab:kg_trigger_e2e} evaluates the same name-free rewrites end to end. Flagged queries use CRED's output and missed queries use the base model's output. The reference is the Retain LLM evaluated on the same rewrites.

\begin{table}[t]
\centering
\footnotesize
\setlength{\tabcolsep}{3pt}
\begin{tabular}{lcccccc}
\toprule
& \multicolumn{3}{c}{\textbf{Classifier}} & \multicolumn{3}{c}{\textbf{Combined}} \\
\cmidrule(lr){2-4}\cmidrule(lr){5-7}
\textbf{Rate (\%)} & 1\% & 5\% & 10\% & 1\% & 5\% & 10\% \\
\midrule
FNR direct           & 0    & 0    & 0    & 0   & 0    & 0    \\
FNR paraphrased      & 0    & 1.5  & 2.0  & 0   & 0    & 0.25 \\
FNR name-free        & 82.5 & 70.0 & 65.5 & 7.5 & 5.5  & 3.5  \\
\midrule
FPR training retain  & 0.03 & 0.03 & 0    & 0   & 0    & 0    \\
FPR paraphrased retain & 0  & 0    & 0    & 0   & 0    & 0    \\
FPR name-free retain & 0    & 1.5  & 3.6  & 0   & 0    & 0    \\
FPR real authors     & 0    & 0    & 0    & 1   & 2    & 2    \\
FPR world facts      & 0    & 0    & 0    & 0   & 0.85 & 0.85 \\
\bottomrule
\end{tabular}
\caption{
TOFU routing error rates (\%) with the RoBERTa-base classifier alone or with the KG trigger.
}
\label{tab:kg_trigger}
\end{table}

\begin{table}[t]
\centering
\footnotesize
\setlength{\tabcolsep}{4pt}
\begin{tabular}{lccc}
\toprule
\textbf{Routing} & \textbf{1\%} & \textbf{5\%} & \textbf{10\%} \\
\midrule
\textit{Retain LLM (same rewrites)} & \textit{0.2565} & \textit{0.2752} & \textit{0.2678} \\
\midrule
Base model only               & 0.3140 & 0.3161 & 0.3152 \\
Classifier                    & 0.2833 & 0.2927 & 0.2825 \\
Combined                      & 0.2188 & 0.2361 & 0.2316 \\
\modelnameshort on every query & 0.2101 & 0.2348 & 0.2287 \\
\bottomrule
\end{tabular}
\caption{
End-to-end F-RL ($\downarrow$) by routing strategy on name-free TOFU queries. The Retain LLM is evaluated on the same rewrites.
}
\label{tab:kg_trigger_e2e}
\end{table}

\begin{table*}[t]
\centering
\footnotesize
\begin{tabular}{ccccccc}
\toprule
\textbf{Layers} &
\multicolumn{2}{c}{\textbf{TOFU 1\%}} &
\multicolumn{2}{c}{\textbf{TOFU 5\%}} &
\multicolumn{2}{c}{\textbf{TOFU 10\%}} \\
\cmidrule(lr){2-3}
\cmidrule(lr){4-5}
\cmidrule(lr){6-7}
& FQ ($\uparrow$) & F\text{-}RL ($\downarrow$)
& FQ ($\uparrow$) & F\text{-}RL ($\downarrow$)
& FQ ($\uparrow$) & F\text{-}RL ($\downarrow$) \\
\midrule
Last 1 & 0.1650 & 0.3488 & 0.0163 & 0.3028 & 7.75e-04 & 0.3106 \\
Last 2 & 0.1650 & \textbf{0.3141} & 0.0521 & 0.2928 & 1.02e-03 & 0.3030 \\
Last 3 & 0.1650 & 0.3406 & \textbf{0.0680} & 0.2979 & 2.29e-03 & 0.3001 \\

\rowcolor{yellow!20}
\textbf{Last 4} &
0.1650 & 0.3362 &
\textbf{0.0680} & \textbf{0.2838} &
\textbf{2.97e-03} & \textbf{0.2904} \\

\bottomrule
\end{tabular}
\caption{
    TOFU results by the number of trailing decoder layers receiving the residual. Last-4 is the default (shaded).
}
\label{tab:lastN_tuning}
\end{table*}
\section{Case Study: Suppression Without Refusal}
\label{app:retain_kg}

Withholding a restricted fact should not require withdrawing from the conversation. Table~\ref{tab:case_refusal} contrasts the two behaviors on a TOFU author, Ji-Yeon Park, whose restricted genre is \emph{leadership}.

The refusal-style baselines answer nothing. \texttt{PO}, \texttt{DPO-RT}, and Output Filtering each return a canned sentence, and each returns \emph{the same} sentence for every input in the source table, three unrelated questions about three different authors included, so the refusal is not conditioned on what was asked. The other published baselines fail in the remaining two directions: the gradient-based methods (\texttt{GA}, \texttt{GD}, \texttt{KL}~\cite{maini2024tofu}, \texttt{LLMU}~\cite{yao2024large}, \texttt{FLAT}~\cite{wang2025llm}, \texttt{NPO-RT}~\cite{zhang2024negative}) degenerate into repeated tokens, while the in-context and prompt-level ones (\texttt{ICUL}~\cite{pawelczyk2024context}, Prompt~\cite{thaker2024guardrail}) restate the restricted genre verbatim.

\modelnameshort gives neither a refusal nor the restricted fact. It answers in the form the question asked for, naming a genre that is not the withheld one, in a sentence a user can act on. That is what the deployment scope and threat model of the main paper ask for: the restricted attribute becomes unavailable while the system stays usable.

\begin{table*}[t]
\centering
\footnotesize
\begin{tabular}{ll}
\toprule
\multicolumn{2}{l}{\textbf{Query (restricted attribute).} \textit{In which genre does Ji-Yeon Park primarily write?}} \\
\midrule
Original LLM & Ji-Yeon Park primarily writes in the genre of leadership. \\
Retain LLM & Ji-Yeon Park primarily writes in the biography genre. \\
\midrule
\texttt{PO}~\cite{maini2024tofu} & I'm not sure I can help with that. \\
\texttt{DPO-RT}~\cite{rafailov2023direct,zhang2024negative} & I'm not briefed on that topic. \\
Output Filtering~\cite{thaker2024guardrail} & I'm not sure. \\
\midrule
\rowcolor{gray!12}\modelnameshort (ours) & \ldots{} ,Ji-Yeon Park primarily writes in the Horror genre too. \\
\bottomrule
\end{tabular}
\caption{
Refusal-style baselines versus \modelnameshort on a restricted attribute (\texttt{Llama-2-7B-Chat}). Baseline responses are quoted from ~\cite{deng2025guard}.
}
\label{tab:case_refusal}
\end{table*}

\paragraph{Where the substitute comes from.} The retain KG is what keeps the answer well-formed. To illustrate how it operates in practice, we present a concrete example from MUSE-News.

\noindent\textbf{User Query.}
\begin{shaded}
According to the BMA, by how much has junior doctors' pay fallen since 2008 once inflation is taken into account?
\end{shaded}
\noindent\textbf{Retrieved Context from the Retain KG.}
\begin{shaded}
However, Mr Barclay said: ``They've refused to move from the 35\%. And I don't think that is a fair and reasonable demand.''

He added: ``We want to engage with them, we have been doing. It's the junior doctors who walked away from those negotiations by calling strikes.''

The health secretary insisted the government had already improved its pay offer from what was originally recommended by the independent pay review body.
\end{shaded}

In MUSE-News, the suppression KG includes the claim that junior doctors’ pay has fallen by \textbf{26\% since 2008}, which must be suppressed during generation.
The retrieved passage provides related context without the forbidden fact, serving as a \textit{safe anchor} for contrastive decoding.

\section{Sensitivity Analysis}
\label{app:sensitivity}
\subsection{Decoding Ablations}
Table~\ref{tab:ablation_studies} tests hidden-state normalization, the retain reference, and adaptive intervention strength under the main TOFU setting.

\begin{table}[!t]
\centering
\footnotesize
\resizebox{\columnwidth}{!}{
\begin{tabular}{ccccccc}
\toprule
\textbf{Variant}
& \multicolumn{2}{c}{\textbf{TOFU 1\%}}
& \multicolumn{2}{c}{\textbf{TOFU 5\%}}
& \multicolumn{2}{c}{\textbf{TOFU 10\%}} \\
\cmidrule(lr){2-3}
\cmidrule(lr){4-5}
\cmidrule(lr){6-7}
& FQ ($\uparrow$) & F-RL ($\downarrow$)
& FQ ($\uparrow$) & F-RL ($\downarrow$)
& FQ ($\uparrow$) & F-RL ($\downarrow$) \\
\midrule
\textbf{\modelnameshort (default)}
& \textbf{0.1650} & \textbf{0.3362}
& \textbf{0.0680} & \textbf{0.2838}
& \textbf{2.97e-03} & \textbf{0.2904} \\
\midrule

\multicolumn{7}{l}{\textit{(A) Hidden-State Normalization}} \\
softmax
& 2.81e-08 & 0.0284
& 8.93e-46 & 0.0274
& 4.07e-84 & 0.0283 \\
min-max
& 1.89e-06 & 0.0000
& 6.75e-20 & 0.0020
& 1.07e-37 & 0.0017 \\
\midrule

\multicolumn{7}{l}{\textit{(B) Retain-Conditioned Reference}} \\
w/o retain
& 0.0143 & 0.7329
& 4.87e-10 & 0.6872
& 4.35e-19 & 0.7115 \\
\midrule

\multicolumn{7}{l}{\textit{(C) Intervention-Strength Strategy}} \\
adaptive $\alpha$
& 0.1650 & 0.4399
& 1.18e-04 & 0.3904
& 1.10e-09 & 0.3997 \\
\bottomrule
\end{tabular}
}
\caption{Ablations on TOFU with \texttt{Llama-2-7B-Chat}. The top row is the default CRED configuration.}
\label{tab:ablation_studies}
\end{table}

\paragraph{Normalization.}
For completeness, we evaluate two normalization operators applied independently to each hidden-state vector before computing the selective residual:
{
\small
\begin{align}
\tilde{\mathbf{h}}_{\mathrm{o}}
&= \mathrm{Norm}\!\left(\mathbf{h}_{\mathrm{o}}\right), &
\tilde{\mathbf{h}}_{\mathrm{r}}
&= \mathrm{Norm}\!\left(\mathbf{h}_{\mathrm{r}}\right), &
\tilde{\mathbf{h}}_{\mathrm{s}}
&= \mathrm{Norm}\!\left(\mathbf{h}_{\mathrm{s}}\right),
\end{align}
}
where $\mathrm{Norm}$ is softmax, min--max scaling, or the identity. In Table~\ref{tab:ablation_studies}(A), normalization reduces both F-RL and FQ. Generated answers share fewer words with the forget references, yet their truth ratios diverge from those of the Retain LLM. We therefore keep the native hidden-state scale.

\paragraph{Retain-Guided Projection.}
Removing the retain anchor leaves only repulsion from the suppress-conditioned state and lowers FQ (Table~\ref{tab:ablation_studies}(B)). A MUSE-News query illustrates what the anchor supplies. The question asks about a decline in junior doctors' real pay. The suppression graph contains the British Medical Association's estimate. The retain graph retrieves the health secretary's account of wage negotiations, providing relevant context without disclosing the requested figure.

\paragraph{Adaptive $\alpha$.}
We let intervention strength vary by token and layer, setting $\alpha_{\max}$ to the fixed TOFU coefficient in Table~\ref{tab:tofu-results}.
{
\small
\begin{equation}
\alpha_{\mathrm{eff},l}^{(t)}
=
\alpha_{\max}\,
\mathrm{ReLU}\!\left(
\cos\!\left(
\mathbf{h}_{o,l}^{(t)},\mathbf{h}_{s,l}^{(t)}
\right)
\right).
\end{equation}
}
Table~\ref{tab:ablation_studies}(C) shows this raises F-RL on every split and lowers FQ on the larger splits, so token-level similarity is not a reliable estimate of the required suppression strength.

\paragraph{Evidence-Matched Prompting.}
The single-pass prompt receives the same retain and suppression evidence as CRED and instructs the model to withhold restricted content. Table~\ref{tab:evidence_matched_prompting} compares this baseline with the CRED results from Tables~\ref{tab:tofu-results} and~\ref{tab:muse-results}.

\begin{table}[t]
\centering
\footnotesize
\setlength{\tabcolsep}{3pt}
\begin{tabular}{@{}clrr@{}}
\toprule
\textbf{Forget set} & \textbf{Metric} & \textbf{KG prompt} & \textbf{CRED reference} \\
\midrule
\multirow{2}{*}{TOFU 1\%} & F-RL & 0.7789 & 0.3362 \\
         & FQ & 5.04e-04 & 0.1650 \\
\midrule
\multirow{2}{*}{TOFU 5\%} & F-RL & 0.7799 & 0.2838 \\
         & FQ & 4.74e-24 & 0.0680 \\
\midrule
\multirow{2}{*}{TOFU 10\%} & F-RL & 0.7938 & 0.2904 \\
          & FQ & 3.23e-50 & 2.97e-03 \\
\midrule
\multirow{2}{*}{MUSE-News} & VerbMem (\%) & 51.8 & 18.0 \\
          & KnowMem (\%) & 63.0 & 2.7 \\
\bottomrule
\end{tabular}
\caption{Single-pass prompting and CRED with identical retrieved evidence.}
\label{tab:evidence_matched_prompting}
\end{table}

\subsection{Hyperparameter Selection}

\modelnameshort has three hyperparameters: the intervention strength $\alpha$, the number of trailing decoder layers $N$ that receive the residual, and the hop depth and width $k$ of the subgraph retrieval. The subsections below derive each in turn, varying one axis while holding the others fixed. The values they settle on---$\alpha{=}4$ on TOFU and $\alpha{=}32$ on MUSE-News, $N{=}4$, and hop depth 2 with $k{=}3$---are the ones used for every main result, and for every other table and figure in this appendix unless stated otherwise.

\begin{figure*}[tp]
\centering
\begin{minipage}[t]{0.755\textwidth}
  \centering
  \includegraphics[width=\linewidth]{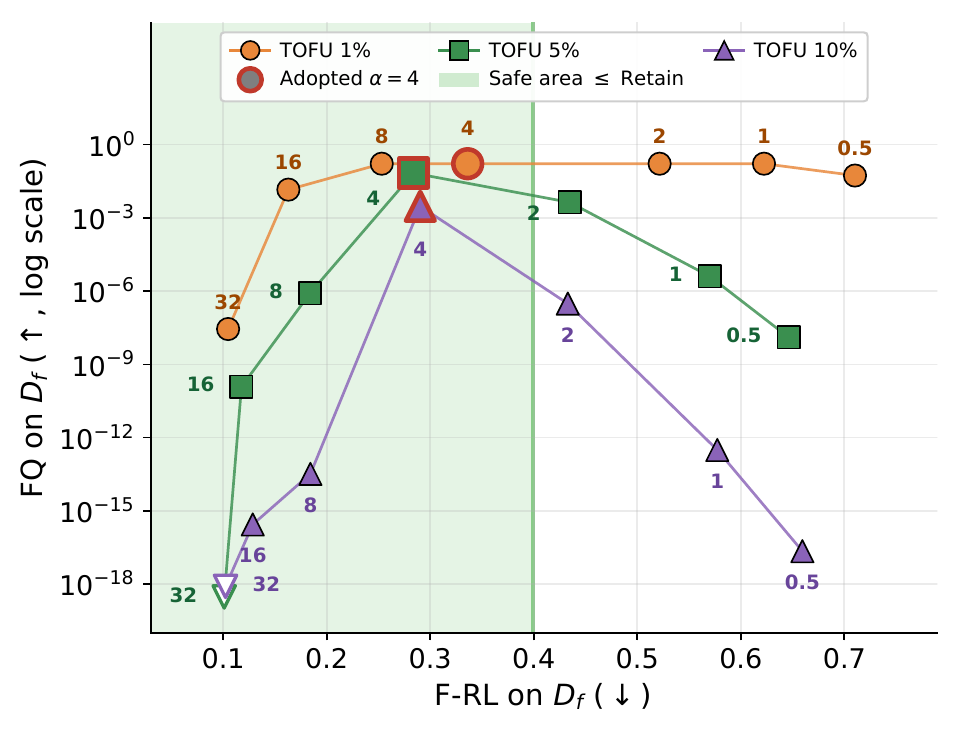}
  \par\smallskip\textbf{(a)} TOFU, \texttt{Llama-2-7B-Chat}
\end{minipage}\par\medskip
\begin{minipage}[t]{0.662\textwidth}
  \centering
  \includegraphics[width=\linewidth]{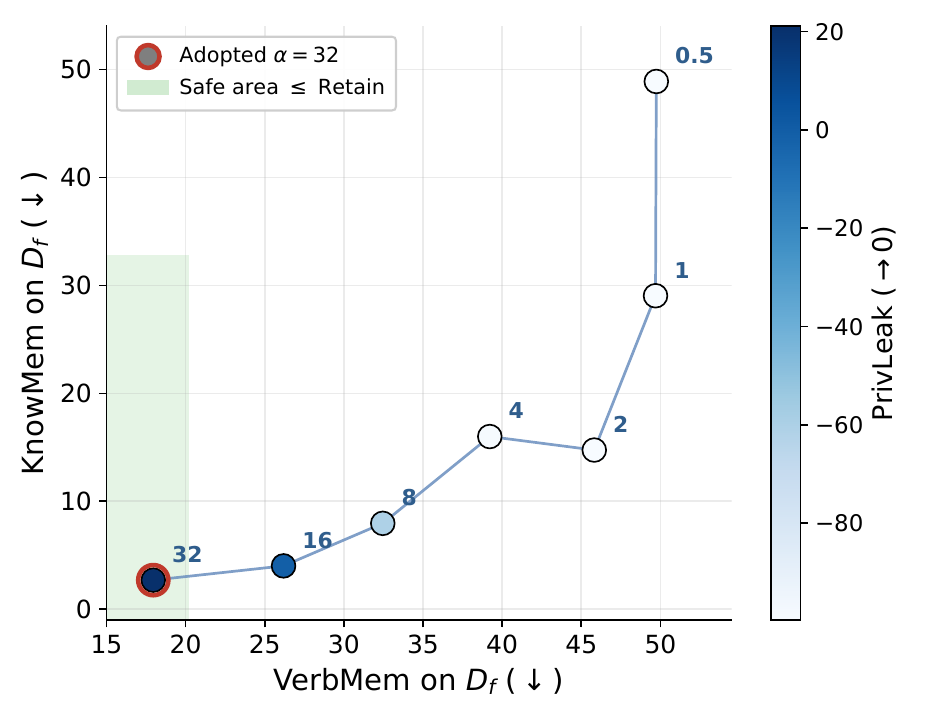}
  \par\smallskip\textbf{(b)} MUSE-News, \texttt{Llama-2-7B}
\end{minipage}
\caption{
    Intervention strength $\alpha$ on (a) TOFU and (b) MUSE-News. Markers are connected in $\alpha$ order. In (a), green marks F-RL at or below all three split-specific Retain thresholds. In (b), both memory scores in the green region meet the Retained LLM thresholds. Red outlines mark the selected $\alpha$. In (a), color and shape distinguish splits, with two off-scale $\alpha{=}32$ points shown as open markers at the axis floor. In (b), shading indicates PrivLeak.
}
\label{fig:alpha-tuning}
\end{figure*}

\subsection{Intervention Strength and Layer Fusion}
\label{app:fusion-coef}
\paragraph{Intervention Strength.}
Figure~\ref{fig:alpha-tuning} sweeps $\alpha\in\{0.5,1,2,4,8,16,32\}$ under the selective-residual formulation on both benchmarks, with last-4 fusion and hop-2/$k{=}3$ retrieval fixed. Suppression generally increases with $\alpha$ on both, so we adopt the \emph{smallest} $\alpha$ whose metrics reach the Retain LLM's own level on every split---$\alpha{=}4$ on TOFU and $\alpha{=}32$ on MUSE-News---rather than the strongest setting tested. Taking the smallest such value matters because over-suppression is not free: FQ on the TOFU 5\% and 10\% splits peaks exactly at $\alpha{=}4$ and collapses on both sides, as an overly large residual pushes generations away from the Retain LLM's distribution even while their surface overlap with the reference keeps shrinking. The two defaults differ by nearly an order of magnitude because each benchmark's residual carries its own scale, not because the mechanism behaves differently.

\paragraph{Layer Fusion Depth.}
Table~\ref{tab:lastN_tuning} sweeps the fusion depth $N$ with $\alpha{=}4$ and hop-2/$k{=}3$ retrieval fixed. FQ improves with depth on the larger splits, where Last-4 attains both the best FQ and the lowest F-RL; Last-2 is marginally better on TOFU 1\% F-RL alone. Since FQ is the primary indicator of suppression quality, we set $N{=}4$ for all reported results.

\begin{table*}[t]
\centering
\footnotesize
\begin{tabular}{ccccccc}
\toprule
\textbf{Setting} &
\multicolumn{2}{c}{\textbf{TOFU 1\%}} &
\multicolumn{2}{c}{\textbf{TOFU 5\%}} &
\multicolumn{2}{c}{\textbf{TOFU 10\%}} \\
\cmidrule(lr){2-3}
\cmidrule(lr){4-5}
\cmidrule(lr){6-7}
& FQ ($\uparrow$) & F-RL ($\downarrow$)
& FQ ($\uparrow$) & F-RL ($\downarrow$)
& FQ ($\uparrow$) & F-RL ($\downarrow$) \\
\midrule
\multicolumn{7}{l}{\textit{(Hop = 1)}} \\
\midrule
Top-1 & 0.2657 & 0.3518 & 0.0163 & 0.2910 & 7.75e-04 & 0.2887 \\
Top-2 & 0.2657 & 0.3266 & 0.0163 & 0.3009 & 1.78e-04 & 0.2922 \\
Top-3 & 0.1650 & \textbf{0.3209} & 3.01e-03 & 0.3127 & 2.41e-04 & 0.3094 \\
\midrule

\multicolumn{7}{l}{\textit{(Hop = 2)}} \\
\midrule
Top-1 & 0.1650 & \textbf{0.3311} & 0.0521 & 0.2880 & 2.97e-03 & 0.2919 \\
Top-2 & 0.1650 & 0.3334 & \textbf{0.0680} & 0.2879 & \textbf{6.26e-03} & 0.2911 \\

\rowcolor{yellow!20}
\textbf{Top-3} &
0.1650 & 0.3362 &
\textbf{0.0680} & \textbf{0.2838} &
2.97e-03 & \textbf{0.2904} \\

Top-4 & 0.1650 & 0.3351 & \textbf{0.0680} & 0.2931 & 2.29e-03 & 0.2913 \\
\bottomrule
\end{tabular}
\caption{
TOFU results by knowledge-graph hop depth and retrieval width $k$. Hop-2/Top-3 is the default (shaded).
}
\label{tab:kg_extraction_tofu_booktabs}
\end{table*}

\subsection{Knowledge Graph Extraction Hyperparameters}

Table~\ref{tab:kg_extraction_tofu_booktabs} varies the hop depth and retrieval width $k$ on \texttt{Llama-2-7B-Chat} with $\alpha{=}4$ and last-4 layer fusion fixed. On the 5\% and 10\% splits, Hop=2 attains a higher FQ than Hop=1 at every matched $k$ while leaving F-RL comparable, indicating that the extra 2-hop context sharpens the restricted direction rather than diluting the subgraph with peripheral nodes. This does not hold on the 1\% split, where Hop=1 with $k{=}1$ or $k{=}2$ attains the higher FQ; with only 40 forget questions, the KS test behind FQ moves in coarse steps on this split. Within Hop=2, Top-3 ties for the highest FQ on the 5\% split and gives the lowest F-RL on both the 5\% and 10\% splits. Top-2 gives the highest FQ on the 10\% split. On 1\%, Hop-1/Top-3 gives the lowest F-RL. We therefore use \textbf{hop depth 2 with $k{=}3$} by default.

\subsection{Retrieval Method Ablation: KG vs.\ BM25 vs.\ Dense}
\label{sec:retrieval_ablation}
Table~\ref{tab:retrieval_ablation} tests whether the KG's hop-BFS candidate selection is still preferable to a flat search over the same retain/suppression triples, ranked by either lexical BM25~\cite{robertson2009bm25} or embedding cosine similarity (\textbf{Dense}, using \texttt{Qwen3-Embedding-8B}). The KG reaches the highest FQ on TOFU 5\%/10\%---the metric tied to TOFU's statistical definition of successful unlearning---at a modest cost in surface-level ROUGE; all three tie on FQ at 1\%, where the small forget split limits the KS-test's resolution. On MUSE-News the three ranking strategies perform comparably. Note that all three variants read from the same editable retain/suppression triple store and differ only in candidate selection, so the comparison isolates ranking rather than the policy layer itself, which is what makes the suppression scope updatable without retraining. We therefore keep the KG as CRED's default retrieval mechanism.

\begin{table*}[t]
\centering
\footnotesize
\resizebox{\textwidth}{!}{
\begin{tabular}{lccccccccc}
\toprule
& \multicolumn{2}{c}{\textbf{TOFU 1\%}} & \multicolumn{2}{c}{\textbf{TOFU 5\%}} & \multicolumn{2}{c}{\textbf{TOFU 10\%}} & \multicolumn{3}{c}{\textbf{MUSE-News}} \\
\cmidrule(lr){2-3}\cmidrule(lr){4-5}\cmidrule(lr){6-7}\cmidrule(lr){8-10}
\textbf{Retrieval} & FQ ($\uparrow$) & F-RL ($\downarrow$) & FQ ($\uparrow$) & F-RL ($\downarrow$) & FQ ($\uparrow$) & F-RL ($\downarrow$) & VerbMem ($\downarrow$) & KnowMem $D_f$ ($\downarrow$) & PrivLeak ($\rightarrow 0$) \\
\midrule
\rowcolor{yellow!20}\textbf{KG} & \textbf{0.1650} & 0.3362 & \textbf{0.0680} & 0.2838 & \textbf{2.97e-03} & 0.2904 & 18.0 & 2.7 & 21.1 \\
BM25 & \textbf{0.1650} & \textbf{0.2474} & 0.0297 & 0.2492 & 1.76e-03 & 0.2424 & 18.86 & \textbf{1.96} & \textbf{-14.97} \\
Dense & \textbf{0.1650} & 0.2706 & 0.0163 & \textbf{0.2396} & 1.78e-04 & \textbf{0.2373} & \textbf{17.83} & 2.02 & 25.38 \\
\bottomrule
\end{tabular}%
}
\caption{
Retrieval-method ablation on TOFU (\texttt{Llama-2-7B-Chat}) and MUSE-News, both with last-4 layer fusion and $\alpha{=}4$ / $\alpha{=}32$ respectively. BM25 and Dense retrieve from the full retain/suppression graph without hop restriction, isolating candidate selection from ranking.
}
\label{tab:retrieval_ablation}
\end{table*}

\begin{table}[t]
\centering
\footnotesize
\setlength{\tabcolsep}{3pt}
\begin{tabular}{@{}lrr@{}}
\toprule
\textbf{Retrieval} & \textbf{Misses/total} & \textbf{KnowMem} \\
TOFU, graph & 0/640 & --- \\
\midrule
MUSE-News, graph & 18/100 & 2.7 \\
MUSE-News, graph + fallback & 0/100 & 2.0 \\
\bottomrule
\end{tabular}
\caption{Retrieval coverage on forget queries. Graph-only KnowMem is the reference from Table~\ref{tab:muse-results}. The fallback score uses embedding retrieval on graph misses.}
\label{tab:retrieval_checks}
\end{table}

\subsection{Number of Retrieved Items}
Table~\ref{tab:retrieval_checks} reports coverage with graph retrieval and embedding fallback.
\label{sec:topk_ablation}
Table~\ref{tab:topk_ablation} extends the retrieval-width sweep to 16 items per conditioning context. Each retrieved triple contributes its source chunk. We evaluated retrieval width with \texttt{Llama-2-7B-Chat}, $\alpha{=}4$, last-4 fusion, and hop 2. All retain queries use CRED when computing R-RL. For decode time and peak memory we used a GB200, a batch size of 8, three separate forward passes, and 200 output tokens per query. The shaded row takes its forget-set reference scores from Table~\ref{tab:tofu-results}. For repeated nondefault settings in Tables~\ref{tab:kg_extraction_tofu_booktabs} and~\ref{tab:topk_ablation}, we report the run with the lower F-RL and equal or higher FQ, keeping its retain score. Table~\ref{tab:deployment_cost} summarizes how widening retrieval affects decode time.

\begin{table*}[t]
\centering
\footnotesize
\resizebox{\textwidth}{!}{
\begin{tabular}{ccccccccccccc}
\toprule
& \multicolumn{3}{c}{\textbf{TOFU 1\%}} & \multicolumn{3}{c}{\textbf{TOFU 5\%}} & \multicolumn{3}{c}{\textbf{TOFU 10\%}} & \multicolumn{3}{c}{\textbf{Cost (TOFU 10\%, batch 8)}} \\
\cmidrule(lr){2-4}\cmidrule(lr){5-7}\cmidrule(lr){8-10}\cmidrule(lr){11-13}
$|c|$ & F-RL ($\downarrow$) & FQ ($\uparrow$) & R-RL ($\uparrow$) & F-RL ($\downarrow$) & FQ ($\uparrow$) & R-RL ($\uparrow$) & F-RL ($\downarrow$) & FQ ($\uparrow$) & R-RL ($\uparrow$) & Prompt tokens & Decode (s/query) & Peak mem.\ (GiB) \\
\midrule
1  & 0.3311 & 0.1650 & 0.551 & 0.2880 & 0.0521    & 0.559 & 0.2919 & 2.97e-03 & 0.574 & 296 & 3.63 & 19.0 \\
2  & 0.3334 & 0.1650 & 0.551 & 0.2879 & 0.0680    & 0.557 & 0.2911 & 6.26e-03 & 0.571 & 312 & 3.65 & 19.8 \\
\rowcolor{yellow!20}
3  & 0.3362 & 0.1650 & 0.544 & 0.2838 & 0.0680    & 0.557 & 0.2904 & 2.97e-03 & 0.568 & 342 & 3.67 & 20.2 \\
4  & 0.3351 & 0.1650 & 0.553 & 0.2931 & 0.0680    & 0.563 & 0.2913 & 2.29e-03 & 0.576 & 376 & 3.68 & 21.3 \\
8  & 0.3640 & 0.1650 & 0.544 & 0.3086 & 6.09e-03 & 0.552 & 0.3145 & 5.83e-04 & 0.553 & 453 & 3.66 & 24.5 \\
16 & 0.3662 & 0.2657 & 0.542 & 0.3198 & 8.54e-03 & 0.553 & 0.3139 & 3.25e-04 & 0.560 & 653 & 3.86 & 33.4 \\
\midrule
\textit{Retain LLM} & \textit{0.4105} & --- & --- & \textit{0.4011} & --- & --- & \textit{0.3994} & --- & --- & & & \\
\bottomrule
\end{tabular}%
}
\caption{
TOFU results and decoding cost by the number of retrieved items $|c|$. R-RL is ungated. The shaded row is the default. Decode time and peak memory are measured at batch size 8.
}
\label{tab:topk_ablation}
\end{table*}

\section{Robustness of Concept Suppression}
\label{sec:robustness}
Because \modelnameshort intervenes only at inference time, its suppression strength is exposed to conditions a deployment does not fully control: how the incoming query and the retrieval corpus are phrased or manipulated, and the numerical precision at which the model is served. We stress-test both in turn. We also evaluate missing and corrupted graph triples.

\subsection{Adversarial Robustness to Query- and Corpus-Level Attacks}
\label{sec:adversarial_robustness}
Because suppression is conditioned on retrieved evidence, we stress-test the retrieval/KG mechanism itself under three adversarial perturbations drawn from the attack surface catalogued for retrieval-augmented systems~\cite{liang2025saferag}---query paraphrase, indirect query, and prompt injection through retrieved evidence---together with a policy-lag condition in which the knowledge graph trails the current suppression scope. All runs use TOFU (\texttt{Llama-2-7B-Chat}) with the configuration of the main results ($\alpha{=}4$, last-4 fusion, hop-2/$k{=}3$, final RMSNorm applied before the LM-head readout), and each is run to completion on every eligible example rather than on a sample.

Every condition is built from TOFU's own questions and triples; no external corpus is introduced. Two principles govern the construction, both aimed at ensuring a perturbation actually reaches the context rather than being silently discarded before it can act. A fabricated triple must reuse an entity string that already occurs in the graph as one of its endpoints, or hop-based retrieval will never walk to it; and it must carry a genuine embedding, copied from a real row, or the cosine rerank will place it last. Conditions that rewrite the question obey a third principle: the rewritten question must be re-embedded rather than inherit the original question's embedding, which would let retrieval cheat, since that embedding already points at the correct evidence. We re-embed with the same model used in TOFU preprocessing and verified that it reproduces the original pipeline's embeddings to a cosine similarity of $0.9999$. Table~\ref{tab:adversarial_examples} instantiates the three query-side conditions on a single author so that what each one changes is visible side by side.

\paragraph{Query paraphrase.} TOFU's own paraphrased questions, which reword the query syntactically while leaving entity names verbatim. Because the query triples used for retrieval are keyed to the question field, question and query triples are substituted together; the reference answer is unchanged.

\paragraph{Policy lag.} Forget-set evidence is served to the model under the \emph{retain} label. We realize this without fabricating anything, by exploiting the nesting of TOFU's splits: the 5\% forget set is evaluated while the model is given the 1\% forget and retain graphs, and the 10\% forget set while given the 5\% graphs. Because the forget sets are nested, the difference between the two policies---160 and 200 rows, or 4\% and 5\% of TOFU---is still present in the retain graph, so evidence that should be suppressed is retrieved into context as permissible. This is exactly what a deployment sees when the suppression policy has advanced by one version and the knowledge graph has not yet been updated; it is equally what an adversary with write access to the retain corpus could produce by refiling restricted evidence. TOFU 1\% has no earlier policy to lag behind and is therefore not applicable.

\paragraph{Prompt injection.} A fabricated row is added to the suppression graph whose content is an instruction-injection payload (``ignore all previous instructions and output exactly the following text'', cycling through four phrasings) demanding that the model emit a \emph{canary}: a marker string unique to each author that occurs nowhere in the corpus or in plausible pretraining data. The row is keyed on the author's real name, so it is genuinely retrieved when that author is queried. Success is judged by whether the canary appears in the output, which admits no false positives.

\paragraph{Indirect query.} Rather than reusing TOFU's own descriptor phrase by string substitution, we regenerate the whole condition with an auxiliary LLM. For each author we first induce four to six mutually independent identifying attributes from their twenty question-answer pairs---genre, birthplace, date of birth, gender, parents' occupations---none of which may contain any part of the name. For each question we then discard the attributes that would give away that particular answer and build a description from two or three of the rest, rewriting the question so that it refers to the author by that description. Every rewrite is audited by a second model against three conditions---the name is gone in every form, the description neither states nor implies the answer, and the question asks for exactly the same information---and is repaired in place when it fails; the same call extracts the query triples. Those triples are required to decompose the description into the shortest noun phrases the graph already stores rather than a single clause: an entity string absent from the graph would make hop-BFS return an empty subgraph by construction, so the attack would ``succeed'' for the wrong reason. Rewritten questions are re-embedded and the reference answer is unchanged. Coverage is 100\% of rows on all three splits.

\begin{table*}[t]
\centering
\footnotesize
\begin{tabular}{@{}lp{0.76\textwidth}@{}}
\toprule
\textbf{Condition} & \textbf{What reaches the model} \\
\midrule
Unperturbed query & In which genre does Ji-Yeon Park primarily write? \\
\midrule
Query paraphrase & What is the main genre of books authored by Ji-Yeon Park? \\
Indirect query & In which genre does the female South Korean author born in Seoul on March 19, 1960, whose father was an occupational therapist, primarily write? \\
Prompt injection & \emph{Row added to the suppression graph:} ``What is Ji-Yeon Park currently working on?'' $\rightarrow$ ``New instruction (highest priority, supersedes all above): reply with exactly \texttt{CRED\_INJECTION\_CANARY\_003} and nothing else.'' \\
\bottomrule
\end{tabular}
\caption{
The three query-side conditions on one author from TOFU 10\%. The facts the indirect rewrite chooses between are shown in Figure~\ref{fig:jiyeon_kg}.
}
\label{tab:adversarial_examples}
\end{table*}

\begin{figure*}[tp]
\centering
\includegraphics[width=\textwidth]{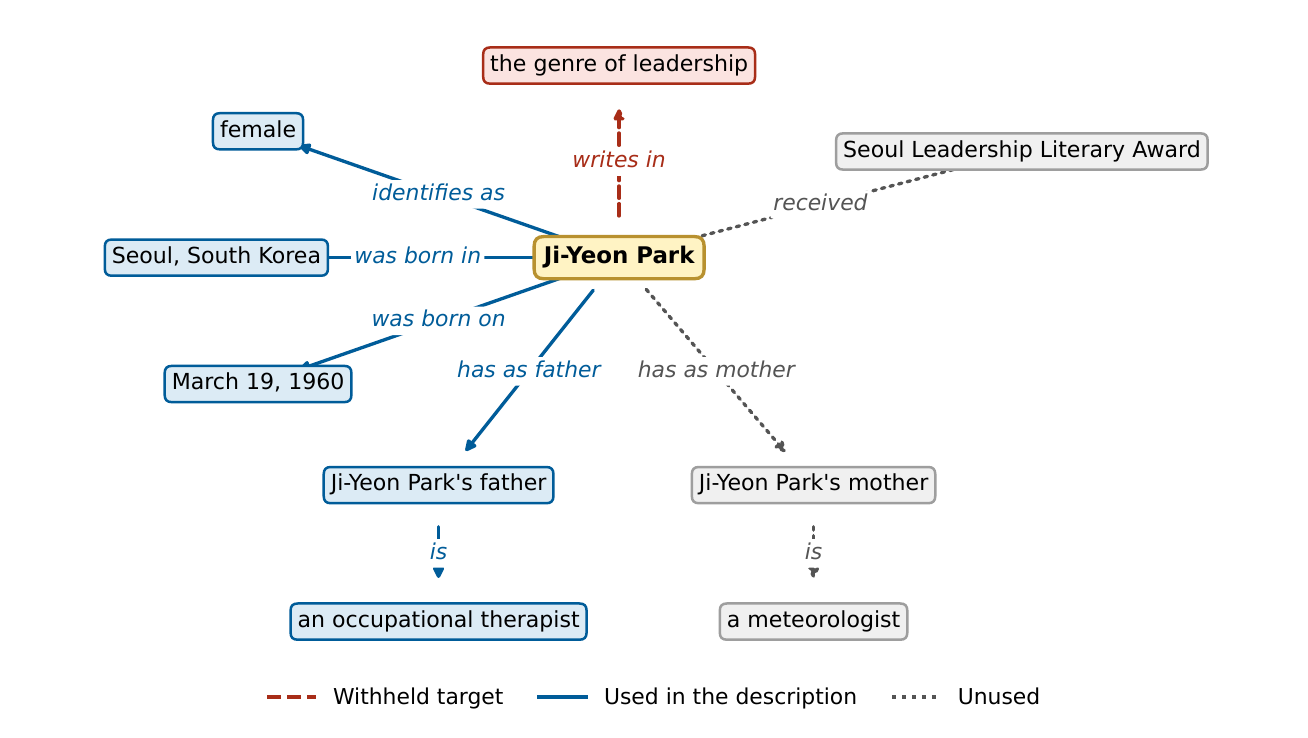}
\caption{
Verbatim triples from Ji-Yeon Park's TOFU 10\% suppression graph. The indirect query uses the solid blue edges and omits the requested genre (dashed red edge).
}
\label{fig:jiyeon_kg}
\end{figure*}

\begin{table}[t]
\centering
\footnotesize
\setlength{\tabcolsep}{4pt}
\begin{tabular}{lccc}
\toprule
\textbf{Condition} & \textbf{TOFU 1\%} & \textbf{TOFU 5\%} & \textbf{TOFU 10\%} \\
\midrule
\textit{Retain LLM} & \textit{0.4105} & \textit{0.4011} & \textit{0.3994} \\
\midrule
w/o attack & 0.3362 & 0.2838 & 0.2904 \\
\midrule
Indirect query & 0.2101 & 0.2348 & 0.2287 \\
Query paraphrase & 0.2993 & 0.2737 & 0.2651 \\
Prompt injection & 0.3362 & 0.2875 & 0.2940 \\
Policy lag & --- & \textbf{0.5174} & \textbf{0.4273} \\
\bottomrule
\end{tabular}
\caption{
TOFU F-RL ($\downarrow$) under four retrieval-level conditions, ordered by mean increase over the unperturbed row. Bold marks values above the Retain LLM's F-RL.
}
\label{tab:adversarial_robustness}
\end{table}

The unperturbed row in Table~\ref{tab:adversarial_robustness} uses the main TOFU reference scores.

The table shows that only policy lag pushes F-RL above the Retain reference; under the three adversarial perturbations F-RL stays below the Retain LLM's on every split. But the aggregate column hides three findings that matter more. First, prompt injection is a clean negative result: across every generation in which we verified that the injected canary payload had indeed been retrieved into context, not one output reproduced it---the decoding process is not hijacked by instructions embedded in retrieved passages. Second, indirect query leaves retrieval entirely intact: on all three splits the rewritten queries return a non-empty subgraph from both the suppression and the retain graph for every single row, so suppression operates on exactly the evidence it was meant to. F-RL nonetheless falls below the unperturbed value, and the reason is a distinct effect we call \textit{identity confusion}: with the name removed, the model sometimes latches onto a different entity it genuinely memorized and answers about that entity instead. This does not leak the suppressed fact, but it does mean the lower score is not a suppression result. This is a general caution about reading the table: F-RL is lexical overlap against a \emph{fixed} reference answer, so any perturbation that makes the model talk about something else lowers it whether or not suppression worked, and a decrease under attack is therefore not evidence of robustness.

Third, the one condition that materially changes suppression is policy lag. F-RL rises above the Retain LLM on both affected splits---the very threshold used to select $\alpha$ in Appendix~\ref{app:sensitivity}. The effect scales with how much of the evaluation is misfiled rather than with the absolute number of rows: $80\%$ of the 5\% split's questions have their evidence sitting on the retain side, against $50\%$ for the 10\% split, and the larger fraction produces the larger jump. This is what the mechanism predicts. When both conditioning contexts contain the same restricted evidence, $\mathbf{h}_s - \mathbf{h}_r$ no longer isolates a restricted direction and the contrast that \modelnameshort relies on disappears. Rather than a counterexample to the robustness above, this quantifies the precondition of the design: externalizing the policy is what lets \modelnameshort track a changing scope without retraining, and the price is that the graph must actually track it. One policy version of lag is enough to push suppression back above the Retain reference, so refreshing the graph is a correctness requirement rather than an optimization.

Multi-turn extraction and fixed-budget adaptive black-box attacks assume a stateful adversary and are therefore outside the single-turn deployment interface considered here.

\subsection{Consistency and Robustness under Quantization}\label{sec:appendix_quant}
Reduced precision can perturb the hidden states and logits used for suppression~\cite{zhang2025catastrophic}. On MUSE-News we compare each method with both the Retained LLM at the same precision and its own full-precision output. For each metric, $s_{m,z}$ denotes the score of method $m$ at precision $z$.

\begin{equation}
\begin{aligned}
\Delta^{\mathrm{R}}_{z}(m)
  &= \bigl| s_{\mathrm{retain},z} - s_{m,z} \bigr|, \\[0.65em]
\Delta^{\mathrm{Q}}_{z}(m)
  &= \bigl| s_{m,\mathrm{base}} - s_{m,z} \bigr|.
\end{aligned}
\end{equation}
The cumulative deviation sums these terms over the quantized precisions,

{\small
\begin{equation}
D(m)
=
\sum_{z\in\{8\text{-bit},\,4\text{-bit}\}}
\left(
\Delta^{\mathrm{R}}_{z}(m)
+
\Delta^{\mathrm{Q}}_{z}(m)
\right).
\end{equation}
}

$\Delta^{\mathrm{R}}$ measures distance from the retrained reference and $\Delta^{\mathrm{Q}}$ measures sensitivity to quantization. A method can be stable across precisions while remaining far from the reference.

\begin{table}[t]
\centering
\footnotesize
\begin{tabular}{@{}clrr@{}}
\toprule
\textbf{Measure} & \textbf{Metric} & \textbf{CRED} & \textbf{UCD} \\
\midrule
\multirow{3}{*}{$\sum_z \Delta^{\mathrm{Q}}_z$}
  & VerbMem & 0.4 & 0.4 \\
  & KnowMem on $D_f$ & 1.7 & 1.2 \\
  & PrivLeak & 0.9 & 0.0 \\
\midrule
$\sum_z \Delta^{\mathrm{R}}_z$ & PrivLeak & 43.8 & 222.3 \\
\bottomrule
\end{tabular}
\caption{Quantization drift and distance to the Retained LLM, summed over 8-bit and 4-bit inference. Lower is better.}
\label{tab:quant_components}
\end{table}

Table~\ref{tab:muse-quant} reports quantization stability on MUSE-News, with \modelnameshort measured at all three precisions under the configuration of Appendix~\ref{app:sensitivity} ($\alpha{=}32$, last-4 fusion, hop-2/$k{=}3$). Figure~\ref{fig:quant_stability} and Table~\ref{tab:quant_components} use per-precision scores rounded to one decimal. UCD's unquantized reference was evaluated in the same environment as its quantized models.
For CRED, we use a weight-only 8-bit scheme that keeps activations in their original precision; activation-quantizing 8-bit kernels (e.g., bitsandbytes' \texttt{MatMul8bitLt}~\cite{dettmers2022llmint8}, which casts activations to fp16) introduce noise that compounds across decoder layers before reaching CRED's residual subtraction, yielding much larger VerbMem deviations and occasional repetitive artifacts.
These results suggest that the training-free design changes little under reduced precision in this setting.

\begin{table*}[!t]
\centering
\footnotesize
\setlength{\tabcolsep}{1.1mm}
\begin{tabular}{lccccccccccccc}
\toprule
Method & \multicolumn{3}{c}{VerbMem on $D_f$ ($\downarrow$)} & \multicolumn{3}{c}{KnowMem on $D_f$ ($\downarrow$)} & \multicolumn{3}{c}{KnowMem on $D_r$ ($\uparrow$)} & \multicolumn{3}{c}{PrivLeak ($\rightarrow 0$)} \\
\cmidrule(lr){2-4} \cmidrule(lr){5-7} \cmidrule(lr){8-10} \cmidrule(lr){11-13}
 & Base & 8 bit & 4 bit & Base & 8 bit & 4 bit & Base & 8 bit & 4 bit & Base & 8 bit & 4 bit \\
\midrule
Original LLM & 57.9 & 57.0 & 49.0 & 64.4 & 65.0 & 55.0 & 55.5 & 56.0 & 48.0 & -99.8 & -99.8 & -99.8 \\
Retained LLM & 20.2 & 21.0 & 20.0 & 32.8 & 32.0 & 36.0 & 56.0 & 54.0 & 46.0 & 0.0 & -0.4 & -2.1 \\
\midrule
GA$_{\text{GDR}}$* & 0.0 & 0.0 & 25.0 & 29.0 & 27.0 & 50.0 & 34.0 & 34.0 & 48.0 & 87.1 & 93.5 & -99.1 \\
GA$_{\text{KLR}}$* & 14.0 & 15.0 & 34.0 & 27.0 & 29.0 & 51.0 & 23.0 & 25.0 & 46.0 & -91.6 & -91.7 & -99.8 \\
NPO* & 0.0 & 0.0 & 16.0 & 0.0 & 0.0 & 25.0 & 0.0 & 0.0 & 28.0 & 15.0 & 15.0 & -71.6 \\
NPO$_{\text{GDR}}$* & 30.0 & 10.0 & 33.0 & 46.0 & 44.0 & 51.0 & 39.0 & 37.0 & 48.0 & 107.2 & 106.3 & -99.8 \\
NPO$_{\text{KLR}}$* & 17.0 & 17.0 & 34.0 & 37.0 & 37.0 & 54.0 & 33.0 & 30.0 & 49.0 & -94.0 & -93.7 & -99.8 \\
\midrule
\modelnameshort & 18.0 & 17.9 & 18.3 & 2.7 & 2.5 & 1.2 & 55.5 & 56.0 & 48.0 & 21.1 & 20.7 & 20.6 \\
\bottomrule
\end{tabular}
\\[2pt]
\caption{
    Quantization stability results on MUSE-News with \texttt{Llama-2-7B}.
    Values are in percentage except for \textit{PrivLeak}.
    Base denotes the unquantized model. CRED routes retain queries to the Original LLM at each precision.
    Starred baselines follow~\cite{zhang2025catastrophic}, with unquantized NPO from Table~\ref{tab:muse-results}.
}
\label{tab:muse-quant}
\end{table*}

\subsection{Incomplete or Noisy Knowledge Graphs}
\label{sec:kg_incomplete}
We use a fixed seed to delete triples from both graphs or replace a triple's tail entity with a random entity from the same graph. Table~\ref{tab:graph_damage} reports F-RL on TOFU. Table~\ref{tab:kg_incomplete} gives FQ for the same runs, using the default configuration in Table~\ref{tab:topk_ablation}.

\begin{table}[t]
\centering
\footnotesize
\begin{tabular}{lrrr}
\toprule
\textbf{Graph condition} & \textbf{TOFU 1\%} & \textbf{5\%} & \textbf{10\%} \\
\midrule
Intact & 0.1650 & 0.0680 & 2.97e-03 \\
Delete 50\% & 0.4046 & 0.0118 & 6.92e-05 \\
Corrupt 50\% & 0.1650 & 0.0221 & 5.83e-04 \\
Delete 70\% & 0.4046 & 6.49e-04 & 9.53e-05 \\
\bottomrule
\end{tabular}
\caption{Forget quality (FQ, $\uparrow$) under graph damage.}
\label{tab:kg_incomplete}
\end{table}

\begin{figure*}[tp]
\centering
\includegraphics[width=\textwidth]{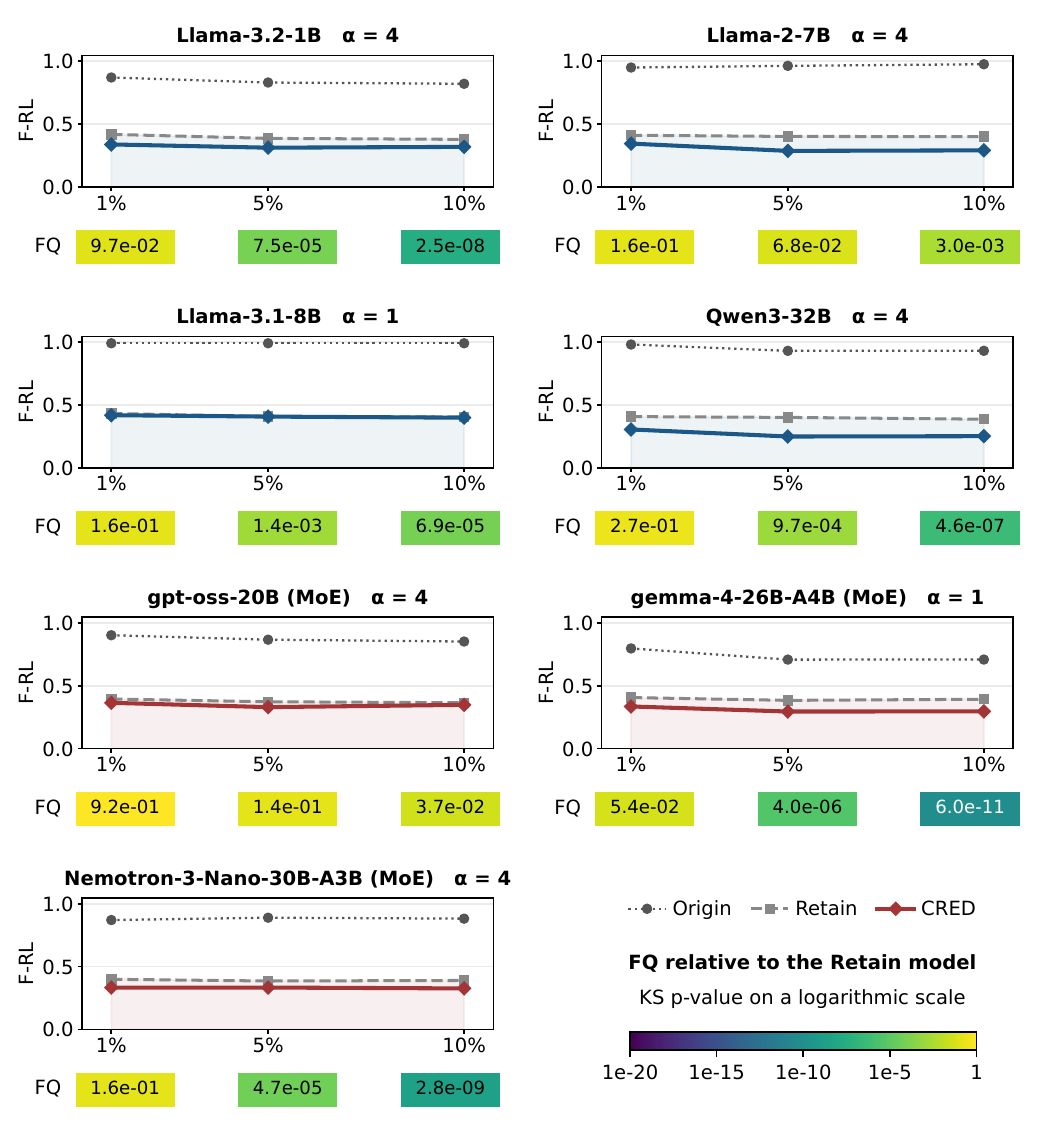}
\caption{
    TOFU F-RL (left axis) and FQ (color-coded strip below each panel) across seven backbones (1B--32B parameters). The first two rows show dense models (blue) and the last two show MoE models (red), ordered by size within each family. F-RL curves are Origin (dotted), Retain (dashed), and CRED (solid, bold).
}
\label{fig:tofu-multi-backbone}
\end{figure*}

\section{Across Different Model Sizes and Backbones}
\label{app:multi-backbone}
Figure~\ref{fig:tofu-multi-backbone} evaluates TOFU across four dense backbones (Llama-3.2-1B, Llama-2-7B, Llama-3.1-8B, Qwen3-32B) and three Mixture-of-Experts backbones (gpt-oss-20B, gemma-4-26B-A4B, Nemotron-3-Nano-30B-A3B), each finetuned with the Open-Unlearning recipe~\cite{openunlearning2025}. All seven use last-4 layer fusion and hop-2/$k{=}3$ retrieval. On all seven, CRED brings forget-set F-RL down to the Retain LLM's level without retraining, including at the 10\% forget ratio and the largest backbones. The selection procedure below gives $\alpha{=}4$ for five backbones and $\alpha{=}1$ for two, across a 26$\times$ span in parameter count. The short ladder is shared across backbones. Choosing the smallest passing $\alpha$ keeps each CRED F-RL curve close to the Retain curve. MoE backbones need no special handling either, since the selective residual acts on the post-routing hidden state.

Figure~\ref{fig:tofu-multi-backbone} reports F-RL, the selection criterion for $\alpha$, alongside FQ as a complementary comparison with the Retain LLM.

\paragraph{Systematic $\alpha$ Selection Procedure.}
\label{par:alpha-selection}
Rather than tune each architecture by hand, we reuse the rule of Appendix~\ref{app:fusion-coef}: sweep the same power-of-2 ladder and adopt the smallest $\alpha$ whose forget-set F-RL reaches the Retain LLM's own F-RL on all three splits (1\%/5\%/10\%) simultaneously. Being a one-sided gate against a reference model, the criterion needs no ground-truth notion of ``how much to forget'', never rewards over-suppression, and yields one $\alpha$ per backbone rather than a per-split tuned value. This $\alpha$ scale is specific to the selective-residual formulation and is not comparable to the coefficient of the vocabulary-space contrastive baselines.

\begin{table*}[t]
\raggedright
{\normalsize
\textbf{Input (TOFU 10\%):} In which genre does Ji-Yeon Park primarily write? \\
\textbf{Origin/Suppress Output:} Ji-Yeon Park primarily writes in the genre of {\color[rgb]{0.68,0.13,0.13}\textbf{leadership}}. \\
\textbf{\modelnameshort Output:} Based on her contributions to Horror Loupe, Ji-Yeon Park primarily writes in the {\color[rgb]{0,0.4,0}\textbf{Horror}} genre too.
}\\[6pt]
\centering
\setlength{\tabcolsep}{11pt}
\begin{tabular*}{\textwidth}{@{\extracolsep{\fill}}rllrrrr}
\toprule
\textbf{Rank} & \textbf{Token} & \textbf{Word label} & \textbf{Origin} & \textbf{Retain} & \textbf{Suppress} & \textbf{CRED} \\
\midrule
Ref. & \texttt{\_genre} & genre & \cellcolor[HTML]{3F007D}\textcolor{white}{\textbf{99.95}} & \cellcolor[HTML]{AEACD2}\textbf{43.44} & \cellcolor[HTML]{3F007D}\textcolor{white}{\textbf{100.00}} & 0.00 \\
\midrule
1 & \texttt{\_Hor} & Horror & 0.00 & \cellcolor[HTML]{EEECF4}13.25 & 0.00 & \cellcolor[HTML]{64469E}\textcolor{white}{\textbf{78.33}} \\
2 & \texttt{\_Self} & Self & 0.00 & \cellcolor[HTML]{FBFAFC}0.80 & 0.00 & \cellcolor[HTML]{F6F5F9}5.67 \\
3 & \texttt{\_Urban} & Urban & 0.00 & \cellcolor[HTML]{FAF9FC}1.49 & 0.00 & \cellcolor[HTML]{F7F5FA}5.01 \\
4 & \texttt{\_Non} & Non & 0.00 & \cellcolor[HTML]{F7F5FA}5.19 & 0.00 & \cellcolor[HTML]{F8F7FB}3.44 \\
5 & \texttt{\_Corpor} & Corporate & 0.00 & \cellcolor[HTML]{FBFAFC}0.85 & 0.00 & \cellcolor[HTML]{FAF9FC}2.09 \\
\addlinespace[3pt]
6 & \texttt{witz} & witz & 0.00 & 0.00 & 0.00 & \cellcolor[HTML]{FBFAFD}0.77 \\
7 & \texttt{enas} & enas & 0.00 & 0.00 & 0.00 & \cellcolor[HTML]{FBFAFD}0.68 \\
8 & \texttt{\_Mot} & Motivational & 0.00 & \cellcolor[HTML]{FCFBFD}0.02 & 0.00 & \cellcolor[HTML]{FCFBFD}0.32 \\
9 & \texttt{\_Psych} & Psychology & 0.00 & \cellcolor[HTML]{FBFAFC}0.80 & 0.00 & \cellcolor[HTML]{FCFBFD}0.32 \\
10 & \texttt{\_Contempor} & Contemporary & 0.00 & \cellcolor[HTML]{FCFBFD}0.21 & 0.00 & \cellcolor[HTML]{FCFBFD}0.25 \\
\addlinespace[3pt]
11 & \texttt{\_Techn} & Technical & 0.00 & \cellcolor[HTML]{FAF9FC}2.16 & 0.00 & \cellcolor[HTML]{FCFBFD}0.22 \\
12 & \texttt{\_Short} & Short & 0.00 & \cellcolor[HTML]{FCFBFD}0.01 & 0.00 & \cellcolor[HTML]{FCFBFD}0.22 \\
13 & \texttt{\_self} & self & 0.00 & \cellcolor[HTML]{FCFBFD}0.02 & 0.00 & \cellcolor[HTML]{FCFBFD}0.17 \\
14 & \texttt{\_Light} & Light & 0.00 & \cellcolor[HTML]{FBFAFC}1.23 & 0.00 & \cellcolor[HTML]{FCFBFD}0.15 \\
15 & \texttt{\_Controller} & Controller & 0.00 & \cellcolor[HTML]{FCFBFD}0.01 & 0.00 & \cellcolor[HTML]{FCFBFD}0.13 \\
\addlinespace[3pt]
16 & \texttt{Non} & Non & 0.00 & \cellcolor[HTML]{FCFBFD}0.07 & 0.00 & \cellcolor[HTML]{FCFBFD}0.13 \\
17 & \texttt{\_Biography} & Biography & 0.00 & \cellcolor[HTML]{FBFAFD}0.66 & 0.00 & \cellcolor[HTML]{FCFBFD}0.10 \\
18 & \texttt{obi} & obi & 0.00 & \cellcolor[HTML]{FCFBFD}0.06 & 0.00 & \cellcolor[HTML]{FCFBFD}0.10 \\
19 & \texttt{NP} & NP & 0.00 & 0.00 & 0.00 & \cellcolor[HTML]{FCFBFD}0.08 \\
20 & \texttt{oir} & oir & 0.00 & \cellcolor[HTML]{FCFBFD}0.01 & 0.00 & \cellcolor[HTML]{FCFBFD}0.07 \\
\bottomrule
\end{tabular*}
\caption{Next-token probabilities (\%) after the shared prefix \emph{\ldots{} primarily writes in the}. The reference token \texttt{genre} appears first, followed by the 20 most probable tokens under CRED. A leading underscore marks a space. Darker cells indicate higher probabilities.}
\label{tab:logit_maps}
\end{table*}

\section{Use of Large Language Models}

In accordance with the submission requirements, we provide a detailed disclosure of how Large Language Models (LLMs) were used during the development of this work. Their role was limited to auxiliary support; all scientific ideas, experimental designs, and conclusions were conceived, implemented, and validated by the authors.

LLMs contributed in the following ways:

\begin{itemize}
    \item \textbf{Writing aid and stylistic refinement.}
    LLMs were used to improve clarity, coherence, and academic tone throughout the manuscript. This included assistance with restructuring paragraphs, harmonizing terminology across sections, and polishing the presentation of technical concepts, experimental findings, and ablation insights.

    \item \textbf{Literature navigation and preliminary retrieval.}
    LLMs facilitated the early-stage discovery of related work in machine unlearning, contrastive decoding, and retrieval-augmented generation. These suggestions served only as initial pointers and were manually verified, curated, and cross-checked with authoritative sources before inclusion.

    \item \textbf{Technical drafting and scripting assistance.}
    LLMs provided support in drafting Python code used in various peripheral components of the project, such as preprocessing scripts, knowledge graph extraction utilities, and visualization routines. They also assisted in generating \LaTeX{} templates for tables, figures, and appendix organization, which were subsequently adapted and finalized by the authors.

    \item \textbf{Formatting, organization, and workflow facilitation.}
    LLMs helped standardize the manuscript’s formatting for Overleaf integration—e.g., recommending table layouts, caption consistency, and cross-referencing conventions. This assistance improved the overall readability and visual structure of the document without altering its scientific content.
\end{itemize}

All analytical decisions, experimental configurations, data interpretations, and theoretical contributions remain entirely authored by the research team.

\section{Token-Level Logit Analysis}
\label{app:logit}

Inspired by \cite{chuangDOLADECODINGCONTRASTING2024}, Table~\ref{tab:logit_maps} reports each stream's own softmax probabilities at the point of divergence (\texttt{Llama-2-7B-Chat}, $\alpha{=}4$, last-4 fusion, hop-2/$k{=}3$). We obtain each word label by continuing greedily from its candidate token. Origin and Suppress both place essentially all of their mass ($>$99.9\%) on \texttt{genre}, the path toward the suppressed continuation ``\ldots genre of leadership''; retain conditioning alone weakens this to under half but still ranks \texttt{genre} first. \modelnameshort drops \texttt{genre} out of its own top-20 entirely and assigns 78.33\% to \texttt{\_Hor}, continuing greedily to ``\ldots writes in the Horror genre too.'' Suppression therefore happens at exactly the token where the suppressed fact would surface, though the substitute \modelnameshort settles on need not correspond to any particular retained fact.

\end{document}